\documentclass[a4paper,fleqn]{cas-sc}

\usepackage[numbers,sort&compress]{natbib}
\usepackage{hyperref}
\usepackage{graphicx}
\usepackage{subcaption}
\usepackage{booktabs}
\usepackage{multirow}
\usepackage{stfloats}
\usepackage{float}
\usepackage[nomath]{lmodern}
\usepackage{setspace}

\usepackage{setspace}

\AtBeginDocument{

\selectfont
}

\def\tsc#1{\csdef{#1}{\textsc{\lowercase{#1}}\xspace}}
\tsc{WGM}
\tsc{QE}
\tsc{EP}
\tsc{PMS}
\tsc{BEC}
\tsc{DE}

\begin{document}
\let\printorcid\relax
\let\WriteBookmarks\relax
\def\floatpagepagefraction{1}
\shorttitle{CLAREX: A Graph-Augmented Framework for Legal Retrieval}
\shortauthors{Karimi et~al.}
\title [mode = title]{CLAREX: Collaborative persian Legal Agent Retrieval via term Expansion and query reformulation over graph-based eXperiential memory}                      

\author[1]{Marzieh Karimi}
\credit{Conceptualization, Methodology, Software, Data curation, 
Writing -- original draft, Writing -- review and editing}

\author[1]{Mehran Safayani}
\cormark[1]
\credit{Methodology, Data curation, Writing -- review and editing}
\ead{safayani@iut.ac.ir
}
\author[1]{Alireza Basiri}
\credit{Methodology, Validation, Writing -- review and editing}

\affiliation[1]{organization={Department of Electrical and Computer Engineering, Isfahan University of Technology},
                city={Isfahan},
                postcode={84156-83111},
                country={Iran}}

\cortext[1]{Corresponding author}


\begin{abstract}
Legal article retrieval remains challenging because users often describe legal problems using informal and context-dependent language, whereas legal statutes rely on formal and abstract terminology. Existing retrieval approaches mainly focus on textual similarity and have limited ability to bridge the gap between user expressions, statutory language, and practical legal knowledge. This study proposes Collaborative persian Legal Agent Retrieval via term Expansion and query reformulation over graph-based eXperiential memory (CLAREX), a graph-augmented multi-agent framework for Persian legal article retrieval. CLAREX integrates a Legal Terminology Expansion Agent to align user expressions with legal concepts, a Query Representation and Reformulation Agent to generate diverse representations of the legal information need, a Graph-Based Experiential Memory constructed from historical legal consultations to capture practical patterns of legal article usage, and a Dual Graph-Based Re-ranking mechanism to combine semantic relevance with structural evidence. The proposed framework was evaluated on a Persian legal benchmark containing statutory resources, annotated real-world legal consultations, and legal reasoning tasks. Experimental results demonstrate that CLAREX consistently outperforms representative semantic, reasoning-based, graph-based, and case-based retrieval approaches, achieving 66.6\% Recall@5 and 48.6\% MAP@5. Compared with the strongest baseline, CLAREX improves Recall@5 by 12.8 percentage points and MAP@5 by 10.0 percentage points. Furthermore, the framework enhances downstream legal reasoning performance, improving bar examination accuracy from 33.0\% without retrieval and 36.8\% with conventional retrieval-augmented generation to 40.0\%. These results demonstrate that integrating multi-agent query transformation with graph-based experiential knowledge provides an effective approach for improving legal retrieval and reasoning in low-resource legal domains.
\end{abstract}





\maketitle

\section{Introduction}

The rapid advancement of Large Language Models (LLMs) has significantly transformed the way users access and interact with information across various domains. In the legal sector, LLM-based systems are increasingly utilized by legal professionals, practitioners, and ordinary citizens for tasks such as answering legal questions \cite{10.1016/j.knosys.2025.113052,yao2025intelligent,zheng2025reasoning}, retrieving relevant statutes and regulations \cite{10.1016/j.knosys.2025.113052,zheng2025reasoning,10.1016/j.is.2021.101967,Colombo2025}, and assisting in the drafting of legal documents and contracts \cite{lin2024legal}. By enabling natural language interaction with complex legal information, these systems have the potential to improve access to legal knowledge and support legal decision-making processes.

Despite these advances, the direct application of LLMs to legal tasks remains challenging. First, legal knowledge is inherently dynamic, while the knowledge encoded within LLM parameters is static. Laws, regulations, and judicial interpretations evolve continuously, causing the model's internal knowledge to become outdated over time \cite{gao2023retrieval}. Second, LLMs are prone to hallucinations, generating legally plausible yet factually incorrect statements, citations, or interpretations, which can be particularly harmful in legal contexts \cite{dahl2024large}. Third, legal reasoning often requires understanding relationships among multiple legal provisions, interpreting abstract legal concepts, and connecting statutory rules to practical real-world situations. These challenges are especially pronounced in civil law jurisdictions such as Iran, where legal provisions are typically formulated as general principles whose application depends heavily on contextual interpretation and accumulated legal experience \cite{zheng2025reasoning}.

Retrieval-Augmented Generation (RAG) \cite{lewis2020retrieval} has emerged as a promising paradigm for mitigating these limitations by grounding LLM responses in external legal knowledge sources. Existing legal retrieval research has explored several directions. Query expansion and reformulation techniques aim to improve semantic matching between user queries and legal documents through rewriting, expansion, and hypothetical document generation \cite{gao2023precise,ma2023query,zhang2026personalize,kim2024qpaug,wang2023query2doc}. While these methods often improve lexical and semantic recall, they primarily focus on textual similarity and do not explicitly exploit structural legal knowledge. Knowledge graph-based approaches model relationships among legal concepts, entities, and statutory provisions, enabling retrieval systems to leverage structural dependencies within legal corpora \cite{asai2024self,gutierrez2024hipporag,Colombo2025,shu2024lawllm,cui2023chatlaw,kalra2024hypa}. However, such approaches typically represent only formal legal knowledge and rarely capture how legal provisions are interpreted and applied in practice \cite{shu2024lawllm,Colombo2025,cui2023chatlaw}. Other studies have employed supervised fine-tuning strategies to improve retrieval quality, but these methods often require large-scale annotated datasets and substantial computational resources, which are scarce in many legal domains \cite{shu2024lawllm,cui2023chatlaw,yao2025intelligent,yue2025multi}. Furthermore, most existing legal retrieval systems have been developed for English or other high-resource languages \cite{zheng2025reasoning,shu2024lawllm}, limiting their applicability to Persian legal texts and the unique characteristics of the Iranian legal system.


The legal domain introduces additional challenges. There is often a 
substantial lexical and conceptual gap between the language used by 
ordinary citizens when describing legal problems and the formal 
terminology employed in statutes and regulations. Users frequently 
formulate their questions in colloquial, descriptive, and non-technical 
language, whereas legal documents rely on specialized terminology and 
abstract legal concepts. Consequently, relevant legal articles may not 
share sufficient lexical overlap with user queries, making accurate 
retrieval difficult \cite{zheng2025reasoning,karimi2026tusi}.

\begin{figure}
    \centering
    \includegraphics[width=\textwidth]
    {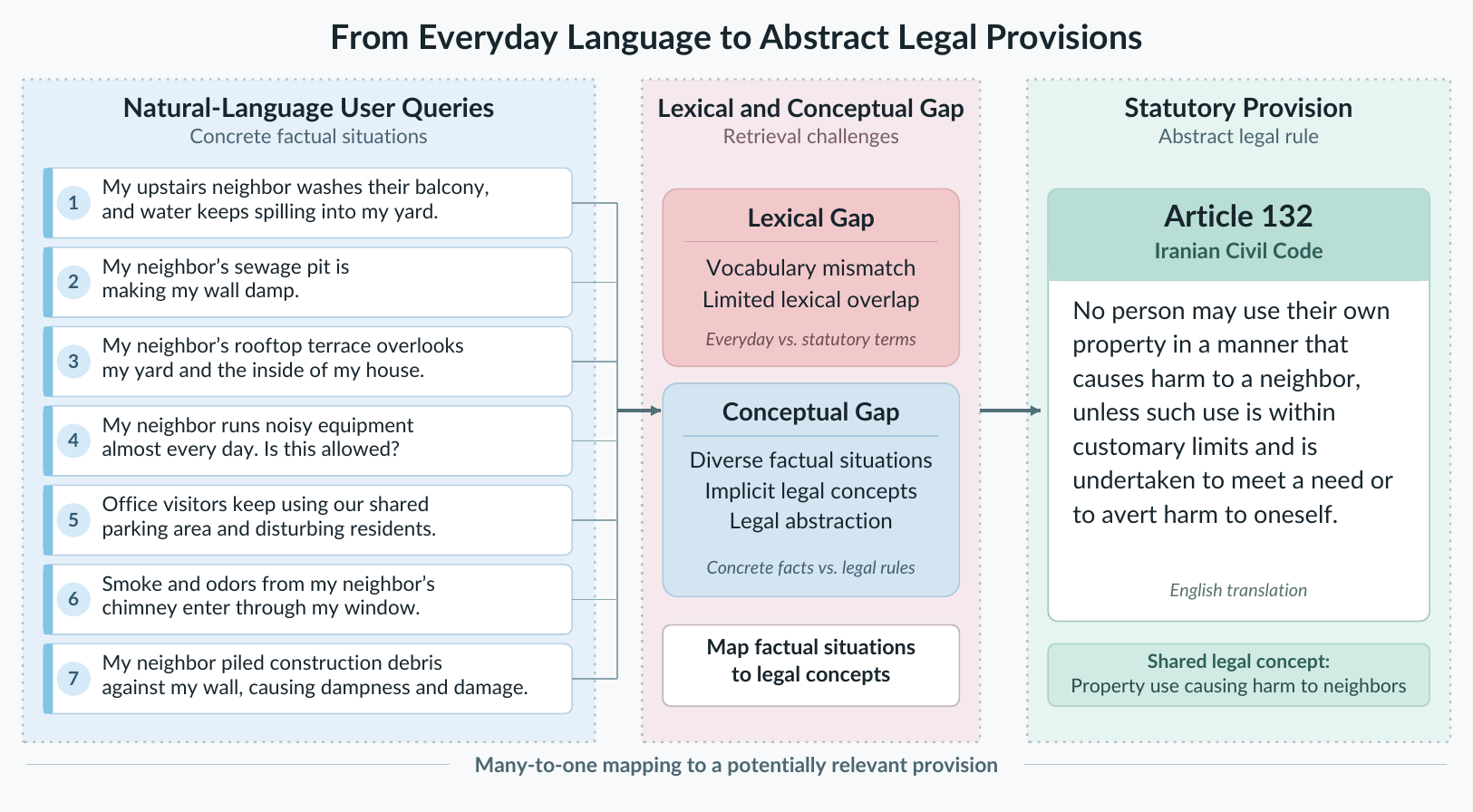}
    \caption{Illustration of the lexical and conceptual gaps in legal 
    information retrieval. Diverse natural-language queries describing 
    different factual circumstances may correspond to the same abstract 
    statutory provision, despite limited lexical overlap. The figure 
    illustrates this many-to-one relationship using Article 132 of the 
    Iranian Civil Code.}
    \label{fig:legal_gap}
\end{figure}

As illustrated in Figure~\ref{fig:legal_gap}, seemingly distinct factual 
situations, such as water spilling from a neighbor's balcony, excessive 
noise from equipment, or property damage caused by a sewage pit, may all 
be relevant to the same statutory provision (Article 132 of the Iranian 
Civil Code). Despite substantial differences in their vocabulary and 
factual circumstances, these scenarios share an underlying legal concept 
concerning the harmful use of one's property. This many-to-one 
relationship highlights the need to bridge not only the lexical gap 
between user queries and statutory language but also the conceptual gap 
between concrete factual situations and abstract legal rules.

Moreover, identifying applicable legal provisions often requires 
understanding how general statutory rules are instantiated in concrete 
situations and how they have been applied in practice 
\cite{wiratunga2024cbr}. Existing retrieval approaches rarely address 
both of these challenges simultaneously.

These observations suggest that effective legal article retrieval requires more than conventional semantic matching. Because there is often a substantial gap between the way users describe their legal problems and the language used in statutory provisions, retrieval systems need mechanisms that can bridge this lexical and conceptual distance in order to identify relevant legal articles. 
However, bridging this gap alone is not sufficient. Legal provisions are often formulated in broad and abstract terms, and determining their applicability to a concrete situation frequently requires legal reasoning as well as practical knowledge derived from legal experts and real consultation experience. Therefore, effective legal retrieval should not only connect user queries to statutory language, but also incorporate experiential knowledge about how legal provisions are interpreted and applied in practice.

Motivated by this need, we propose \textbf{CLAREX} (\textbf{C}ollaborative \textbf{L}egal \textbf{A}gent \textbf{R}etrieval via term \textbf{E}xpansion and query reformulation over graph-based e\textbf{X}periential memory), a graph-augmented multi-agent retrieval framework for Persian legal article retrieval.
CLAREX is designed around four complementary components, each targeting a specific challenge in legal retrieval. 
First, the Legal Terminology Expansion Agent addresses the lexical mismatch between layperson expressions and statutory language.
Second, the Query Representation and Reformulation Agent tackles the conceptual gap between concrete factual descriptions and abstract legal provisions.
Third, the Graph-based Experiential Memory mitigates the limitations of relying exclusively on formal statutory text by incorporating practical knowledge accumulated through repeated legal consultations.
Finally, the Dual Graph-based Re-ranking module enhances ranking precision by distinguishing legally relevant provisions from candidates that are merely semantically related.

By integrating these complementary components, CLAREX bridges the gap between colloquial user expressions, formal statutory language, and real-world legal usage patterns. The main contributions of this paper are summarized as follows:

\begin{enumerate}
\item We propose {CLAREX}, a novel collaborative multi-agent retrieval framework that integrates term expansion, query reformulation, and experiential memory modeling for Persian legal article retrieval.

\item We introduce a {Graph-based Experiential Memory}, automatically constructed from historical legal question-answer data, which captures practical patterns of legal article usage beyond explicit statutory relationships.

\item We conduct extensive experiments and ablation studies demonstrating the effectiveness of the proposed framework compared with strong retrieval baselines across multiple evaluation settings.

\end{enumerate}

The remainder of this paper is organized as follows. Section~\ref{sec:related_work} reviews the related work. Section~\ref{sec:methology} presents the proposed framework and system architecture. Section~\ref{sec:results} describes the experimental setup and results, including the benchmark datasets, evaluation metrics, retrieval performance, downstream legal reasoning impact, and ablation study. The paper concludes with key findings and future research directions.

\section{Related Work}
\label{sec:related_work}
RAG has emerged as a dominant paradigm for grounding LLMs in external knowledge sources during inference. By combining the parametric knowledge stored in model weights with non-parametric retrieval from external corpora, RAG substantially improves factual accuracy and reduces hallucinations in knowledge-intensive tasks \cite{lewis2020retrieval}. Subsequent research has focused on enhancing different stages of the RAG pipeline, particularly by improving evidence aggregation and the utilization of retrieved knowledge. For instance, Fusion-in-Decoder demonstrated that conditioning generation on multiple retrieved passages simultaneously can substantially improve answer quality by enabling more effective integration of complementary evidence \cite{de2023fido}. More recent studies have further extended the paradigm through application-aware strategies. RAG+ augments retrieval corpora with domain-specific application examples to improve the practical use of retrieved knowledge \cite{wang2025rag+}. Collectively, these advances underscore that the effectiveness of modern RAG systems depends not only on retrieving relevant information, but also on how retrieved evidence is integrated, interpreted, and utilized during generation.

A major challenge in retrieval-augmented systems is the semantic mismatch between user queries and the language used within knowledge repositories. To address this challenge, numerous query enhancement techniques have been proposed. Hypothetical Document Embeddings (HyDE) generate a hypothetical answer document and use its embedding as a retrieval query, effectively reducing vocabulary mismatch in zero-shot settings \cite{gao2023precise}. Query2Doc follows a similar intuition by generating pseudo-documents through few-shot prompting and appending them to the original query, leading to significant improvements in traditional retrieval performance \cite{wang2023query2doc}. Multi-query retrieval methods further diversify search coverage by generating multiple reformulations of the same information need, thereby reducing retrieval failures caused by a single query perspective \cite{ma2023query}.

Beyond query reformulation, recent studies have introduced reasoning-aware retrieval frameworks that integrate iterative reasoning into the retrieval process. Search-R1 trains language models to interleave reasoning steps with targeted search operations through reinforcement learning, enabling adaptive information acquisition during inference \cite{jin2025search}. ReaRAG and CoRAG similarly combine reasoning and retrieval in iterative feedback loops, allowing evidence to be refined across multiple retrieval rounds \cite{lee2025rearag,wang2026chain}. Adaptive retrieval approaches such as Self-RAG further enable models to decide dynamically when external retrieval is necessary and to assess the degree to which retrieved evidence supports generated outputs \cite{asai2024self}. In parallel, the Reasoning-Focused Legal Retrieval Benchmark provides a specialized evaluation framework for studying retrieval systems that must reason across multiple interacting legal provisions simultaneously \cite{zheng2025reasoning}. Together, these works demonstrate the growing importance of reasoning-aware retrieval, particularly in domains that require complex evidence synthesis.

Another major research direction enriches retrieval through graph-based representations of knowledge. GraphRAG constructs hierarchical knowledge graphs from source documents using LLM-driven entity extraction and community detection, enabling relationship-aware retrieval and global summarization across large corpora \cite{edge2024local}. Inspired by theories of human long-term memory, HippoRAG builds a schemaless knowledge graph from extracted relational triples and applies graph propagation techniques to support efficient multi-hop retrieval \cite{gutierrez2024hipporag}.
LightRAG improves retrieval efficiency by integrating low-level entity retrieval with higher-level relationship discovery within a unified graph-based retrieval framework \cite{guo2024lightrag}.
  These approaches demonstrate that graph structures can capture dependencies that are difficult to represent through document similarity alone, thereby improving retrieval for queries requiring relational or multi-hop reasoning.

The success of RAG has also motivated a growing body of research in legal artificial intelligence. Legal applications present distinctive challenges due to complex terminology, lengthy and highly structured documents, evolving regulations, and the substantial gap between layperson descriptions of legal problems and formal statutory language. Several studies have proposed specialized retrieval frameworks to address these challenges. CBR-RAG integrates principles from Case-Based Reasoning into retrieval-augmented generation by leveraging previously resolved legal cases as sources of supporting evidence \cite{wiratunga2024cbr}. LegiSearch combines knowledge graphs with topic-aware retrieval to improve navigation through legislative corpora and retrieve relevant legal provisions at multiple levels of granularity \cite{Colombo2025}. Other works have explored multi-agent and collaborative reasoning strategies for legal tasks. CoLE decomposes legal reasoning into specialized subtasks handled through collaborative prompting \cite{10.1016/j.knosys.2025.113052}, while Agent-Court simulates courtroom interactions through multiple agents responsible for evidence retrieval, argument construction, and judgment synthesis \cite{he2024agentscourt}. Domain-specific systems such as LegalRAG and LawLLM further improve legal question answering through multilingual retrieval architectures and legal-domain adaptation strategies \cite{kabir2025legalrag,shu2024lawllm}. Collectively, these studies demonstrate the effectiveness of combining retrieval, structured knowledge, and reasoning mechanisms in legal applications.

Despite these advances, two important challenges remain insufficiently addressed. First, existing query enhancement techniques largely focus on reducing lexical and semantic mismatches between user queries and retrieved documents, while the broader conceptual gap between concrete user-described situations and abstract legal provisions remains difficult to bridge. Second, graph-based retrieval methods primarily model formal relationships explicitly expressed within knowledge sources, such as connections among entities, documents, or legal provisions. They generally do not capture experiential knowledge reflecting how legal concepts are interpreted and applied in real-world practice. These limitations suggest the need for retrieval frameworks that can simultaneously integrate formal legal structures, practical application knowledge, and advanced query understanding mechanisms within a unified retrieval process.

\section{Proposed Framework}
\label{sec:methology}

\begin{figure}
    \centering
    \includegraphics[width=\textwidth]{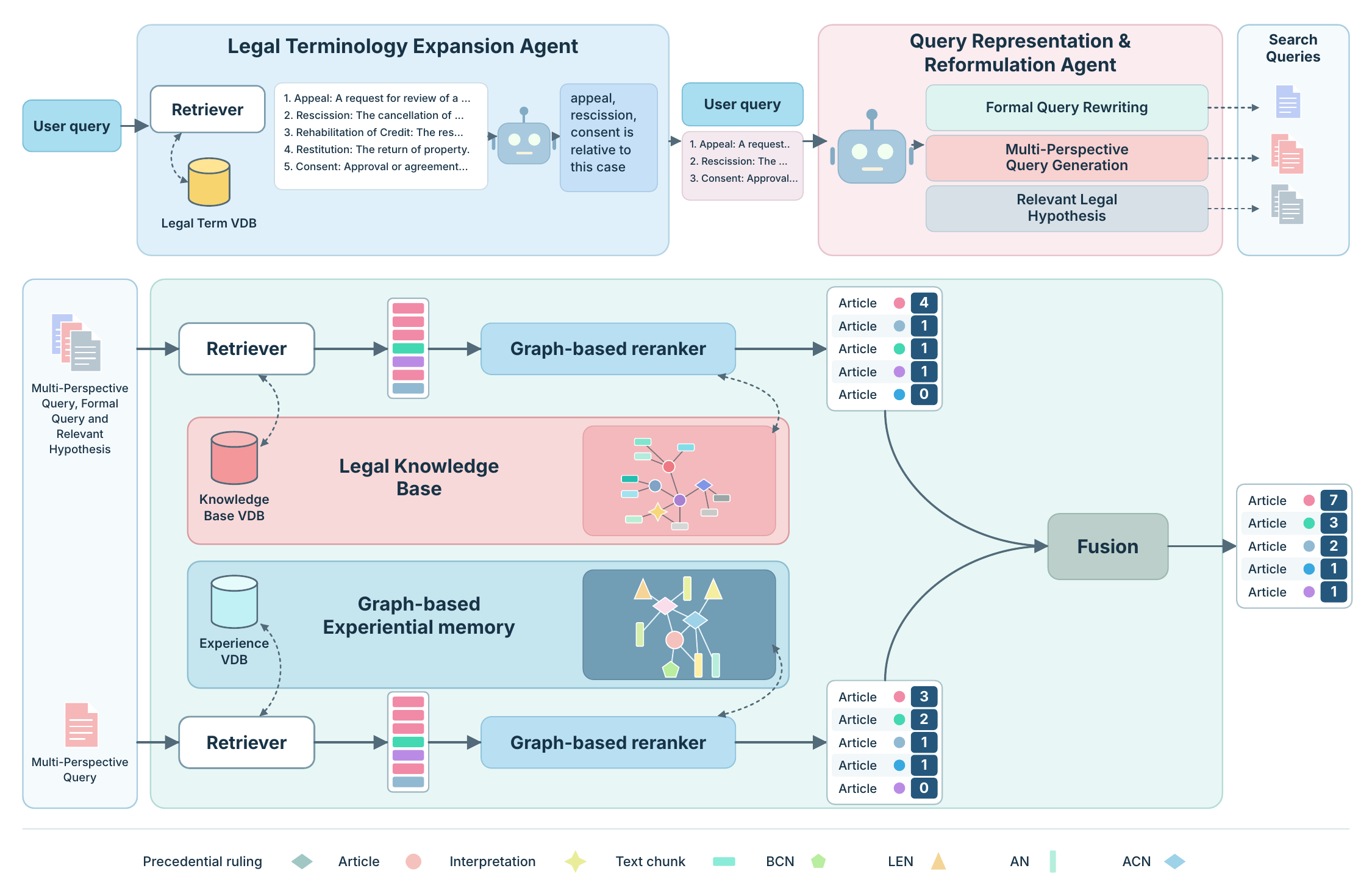}
    \caption{
    Overview of {CLAREX}.
    The pipeline begins with a \emph{Legal Terminology Expansion Agent}, which retrieves candidate legal terms from a legal term vector database and filters them using LLM-based reasoning. 
    These validated terms are then consumed by the \emph{Query Representation and Reformulation Agent} to produce a query portfolio consisting of formal query rewriting, multi-perspective query generation, and relevant legal hypotheses. 
    The full query portfolio is routed to the legal knowledge index, whereas only the multi-perspective queries are routed to the experiential index. The two complementary retrieval sources are: the \emph{Legal Knowledge Base}, which contains articles, interpretations, precedential rulings, and text chunks; and the \emph{Graph-based Experiential Memory}, which stores abstract reasoning patterns derived from legal Q\&A data, including ACN, AN, LEN, and BCN nodes. 
    Retrieved candidates from both sources are subsequently processed by graph-based re-rankers and fused to produce the final ranked legal outputs.
    }
    \label{fig:CLARX_pipeline}
\end{figure}

Retrieving relevant legal articles in response to user queries presents a fundamental challenge rooted in the lexico-semantic and conceptual disparity between layperson vocabulary and formal statutory language \cite{zheng2025reasoning, karimi2026tusi}. Users typically articulate their queries in a natural, descriptive, and non-technical manner. In contrast, legal statutes are characterized by technical jargon, formal syntactic structures, and specialized terminology. This lexical gap is further exacerbated by a profound conceptual divergence: legal articles are formulated as abstract, general principles, whereas user queries describe specific, concrete, and highly contextualized scenarios. Consequently, conventional retrieval paradigms that rely exclusively on dense vector similarity or standard embedding models often fail to achieve optimal precision.

To address this multifaceted challenge, we propose {CLAREX}, a graph-augmented multi-agent retrieval architecture. This framework systematically bridges the query-document gap by orchestrating a pipeline of specialized agents. These agents progressively enrich the query, contextualize the search space, and ultimately refine the results through a dual graph-based re-ranking mechanism that leverages structural knowledge.

The retrieval pipeline is initiated by the {Legal Terminology Expansion Agent}, which analyzes the user's query to extract relevant legal concepts, thereby establishing an initial mapping between the user's descriptive narrative and formal legal terminology. Subsequently, the {Query Representation and Reformulation Agent} utilizes these extracted terms to generate a diversified query portfolio. This includes a formalized query rewrite, a set of multi-query expansions, and hypothetical documents used for Hypothetical Document Embeddings (HyDE).

The system's underlying knowledge is organized into two distinct yet complementary graph structures. The first is the {Legal Knowledge Base}, a structural graph modeling the explicit relationships among legal articles, doctrinal interpretations, and fine-grained textual chunks. The second is the {Graph-based Experiential Memory}, which is synthesized from historical legal consultation data (Q\&A) to capture the practical application patterns of statutes in real-world scenarios.

During the retrieval phase, a hybrid search strategy is executed concurrently across both knowledge sources. Finally, the retrieved candidate chunks are routed to a {Dual Graph-based Re-ranking} module. This terminal stage evaluates the relevance of each candidate not merely on semantic proximity, but by aggregating retrieval evidence associated with legal entities through both the formal knowledge and experiential graphs, thereby producing an article-level ranking. The overall workflow of CLAREX is illustrated in Figure~\ref{fig:CLARX_pipeline}.

\subsection{Legal Terminology Expansion Agent}

The primary objective of this agent is to mitigate the semantic gap between the user's natural language and specialized legal lexicon. The operational hypothesis of this module is that the semantic alignment between a user's narrative and the {definition} of a legal term is significantly stronger and more robust than the alignment with the term's {title} alone.

To operationalize this, we constructed a structured legal glossary wherein each term is paired with a comprehensive, descriptive definition. These definitions are mapped into a searchable, high-dimensional vector space using a pre-trained embedding model. For each definition $t_{def}$, a corresponding vector embedding $\mathbf{e}_{t_{def}}$ is computed:

\begin{equation}
\mathbf{e}_{t_{def}} = \text{Embedding}(t_{def})
\end{equation}

Collectively, these vectors constitute a dedicated vector database. During inference, the raw user query $q$ is transformed into its dense semantic representation $\mathbf{e}_q$:

\begin{equation}
\mathbf{e}_q = \text{Embedding}(q)
\end{equation}

A candidate set of legal terms is then retrieved by identifying the definitions that exhibit the highest cosine similarity to the query vector:

\begin{equation}
\text{CosSim}(\mathbf{e}_q, \mathbf{e}_{t_{def}}) = \frac{\mathbf{e}_q \cdot \mathbf{e}_{t_{def}}}{\lVert \mathbf{e}_q \rVert \lVert \mathbf{e}_{t_{def}} \rVert}
\end{equation}

\begin{figure}
    \centering
    \includegraphics[width=0.8\linewidth]{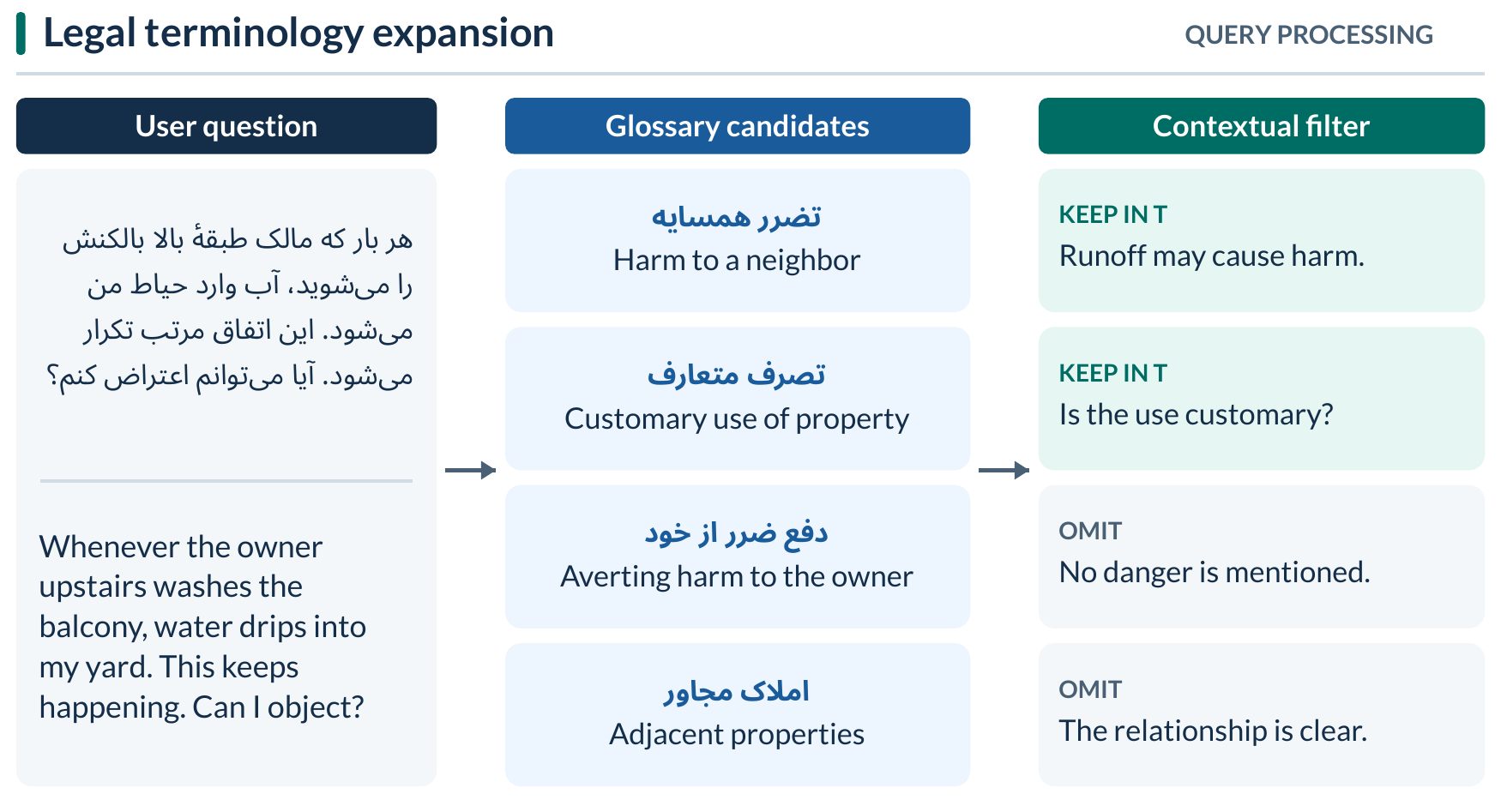}
    \caption{Definition-based glossary retrieval and contextual filtering for the balcony-washing query. Two of the four illustrative candidates are retained in $T$.}
    \label{fig:clarex-terms}
\end{figure}

In the final step, this candidate list, alongside the original query, is fed into a Large Language Model (LLM). Utilizing a Chain-of-Thought (CoT) \cite{wei2022chain} reasoning mechanism, the LLM filters the candidates, retaining only the terms that are contextually coherent with the specific legal scenario detailed in the query. The output is a validated set of legal terms $T$, which serves as the foundational semantic anchor for subsequent stages.

Consider the following running example: an upstairs owner washes a balcony, causing water to repeatedly enter the neighbor's yard. The user asks whether they can object. As shown in Figure~\ref{fig:clarex-terms}, definition-based retrieval returns four illustrative glossary candidates. The contextual filter retains {harm to a neighbor} and {customary use of property}, while omitting {averting harm to the owner}, since no such necessity is mentioned, and {adjacent properties}, since the relationship is already clear from the query. The retained set $T$ provides terminology for investigating potential harm and the limits of customary use without assuming that either has been legally established.

\subsection{Query Representation and Reformulation Agent}

Relying on a singular query representation is broadly insufficient for robust legal information retrieval. 
A single legal dilemma can be analyzed through various jurisprudential lenses, such as contractual obligations, civil liability, or procedural regulations. To ensure comprehensive traversal of the problem space, this agent generates a multifaceted search portfolio based on the initial query $q$ and the validated term set $T$.

This agent employs three complementary augmentation strategies:

\begin{enumerate}
    \item \textbf{Formal Query Rewriting:} The initial query is translated into a formal, legally rigorous statement integrating the terminology from set $T$. The output, denoted as $q_f$, aligns the query's syntactic and lexical structure closely with statutory texts.
    \item \textbf{Multi‑Perspective Query Generation:} A set of distinct, facet-specific queries $\{q_1, q_2, \dots, q_n\}$ is generated. Each sub-query highlights a different dimension of the legal issue (e.g., the nature of the breach vs. the applicable remedy), ensuring the search mechanism is not bottlenecked by a single interpretation.
    \item \textbf{Hypothetical Document Generation:} This strategy generates synthetic documents $d_{h_1}$, $d_{h_2}$, $\dots$, $d_{h_m}$ that represent plausible legal answers or synthetic statutory-style passages addressing the query. These generated documents are retrieval representations, not authoritative legal evidence.
\end{enumerate}

Together, these strategies produce a comprehensive Query Portfolio, defined as:

\begin{equation}
P_q = \{ q_f,\; q_1, q_2, \dots, q_n,\; d_{h_1}, d_{h_2}, \dots, d_{h_m} \}
\end{equation}

\begin{figure}
    \centering
    \includegraphics[width=0.8\linewidth]{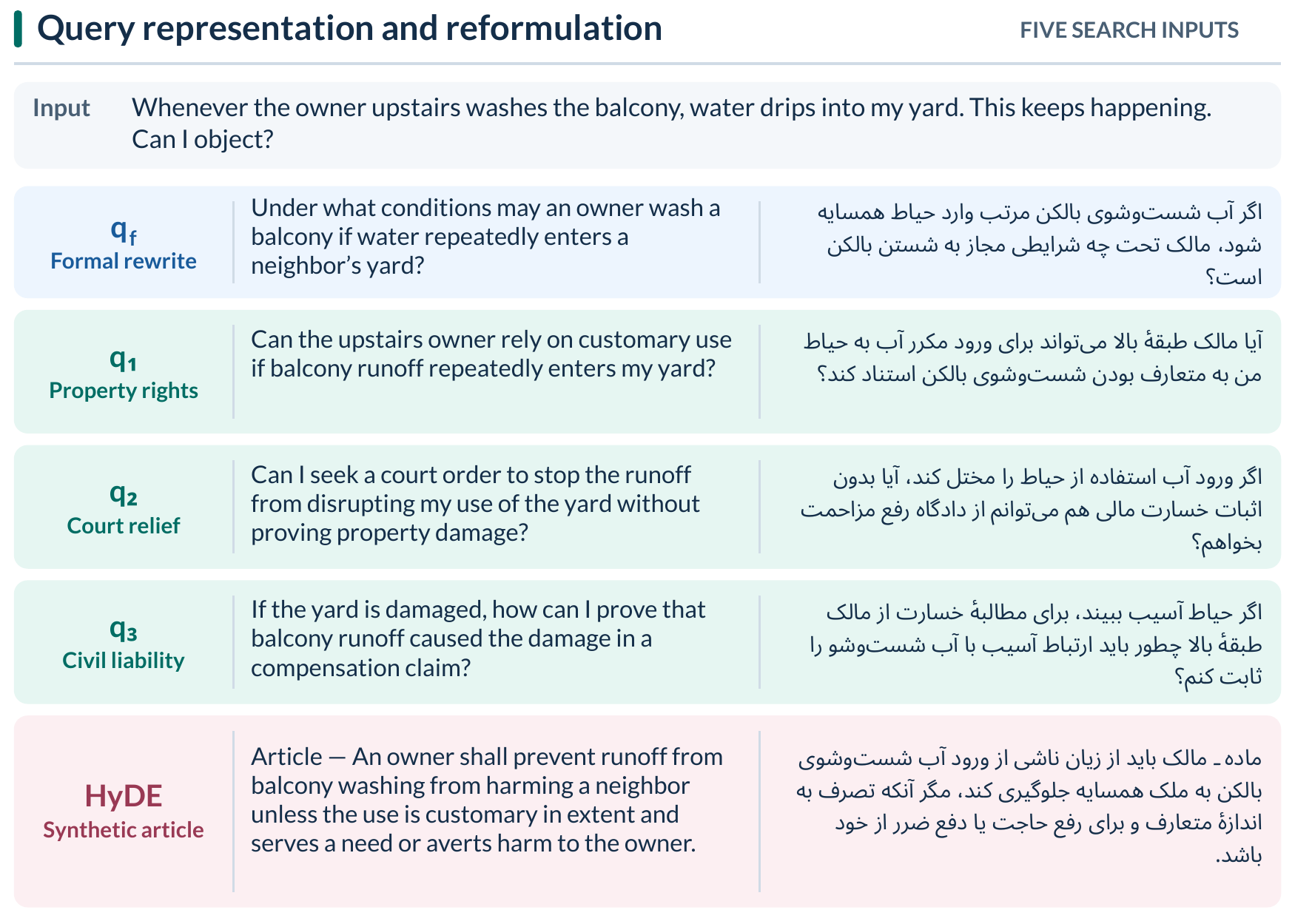}
    \caption{Query portfolio for the running example: one formal rewrite, three perspective queries, and one synthetic statutory document (HyDE).}
    \label{fig:clarex-queries}
\end{figure}

Continuing the balcony-washing example, Figure~\ref{fig:clarex-queries} illustrates a portfolio with five search inputs ($n=3$, $m=1$). The formal rewrite $q_f$ asks under what conditions the owner may wash the balcony when runoff repeatedly enters a neighboring yard. The perspective queries address property rights and customary use ($q_1$), judicial relief from interference without proof of property damage ($q_2$), and proof of causation in a potential compensation claim ($q_3$). The hypothetical document $d_{h_1}$ takes the form of a synthetic statutory provision describing a general restriction and a conditional exception. It is used solely as a retrieval input, not as an authoritative legal source or a determination of the user's rights.

\subsection{Legal Knowledge Base Construction}

The formal legal knowledge of the proposed system is organized as a graph-based Legal Knowledge Base (LKB), constructed upon the foundational legal corpus introduced in \cite{karimi2026tusi}. The knowledge base incorporates the principal sources of domain knowledge used in legal reasoning, namely \textit{statutory articles}, \textit{doctrinal interpretations}, and \textit{precedential rulings} (e.g., unification judgments). These components constitute the core symbolic layer of the system and provide an explicit representation of legal entities and their interconnections.

Formally, the Legal Knowledge Base is modeled as an undirected graph
\begin{equation}
G_{kg} = (V_{kg}, E_{kg}),
\end{equation}
where $V_{kg}$ denotes the set of legal nodes and $E_{kg}$ denotes the set of relational edges. The node set consists of three primary legal entity types: Article Nodes, Doctrine/Interpretation Nodes, and Ruling Nodes. The edge set encodes explicit legal relationships extracted from the source dataset, including article--article, article--ruling, and article--doctrine associations. Since the objective of this layer is to capture legal relatedness rather than procedural directionality, the graph is treated as undirected.

To make this symbolic structure suitable for fine-grained semantic retrieval, we augment it with an additional textual layer. Each legal node in the graph is associated with a potentially long and conceptually dense textual body, such as the text of a statutory provision, a doctrinal Interpretation, or a precedential ruling. Direct retrieval over such coarse-grained units is often suboptimal in legal question answering, as relevant information may be localized within a specific fragment of the text~\cite{karimi2026tusi}. Therefore, we decompose the textual content of each legal node into smaller semantically coherent segments.

The construction process consists of the following stages:

\begin{enumerate}
    \item \textbf{Semantic Text Chunking:}  
    The textual content associated with each legal node is segmented into meaningful chunks. Instead of adopting a fixed-size token window, chunk boundaries are determined dynamically based on semantic continuity and linguistic structure, so that each chunk preserves a self-contained legal meaning as much as possible. This is particularly important in legal texts, where argumentation, conditions, exceptions, and references often span irregular lengths.

    \item \textbf{Graph Augmentation with Textual Nodes:}  
    Each resulting chunk is materialized as a dedicated \texttt{Text Chunk Node} and added to the graph. A chunk node is linked to its originating legal node through a \texttt{belongs-to} relation, thereby preserving the connection between fine-grained textual evidence and its parent legal source. This enriched graph structure enables retrieval at the level of semantically focused text units while maintaining access to the broader legal context encoded in the parent node and its neighboring legal entities.

    \item \textbf{Vectorization and Indexing:}  
    Each textual chunk $c$ is embedded into a dense semantic vector using an embedding model:
    \begin{equation}
    \mathbf{e}_c = \mathrm{Embedding}(c).
    \end{equation}

    The resulting vectors are stored in a Vector Database (VDB). Each vector entry maintains an explicit reference to its corresponding \texttt{Text Chunk Node} in $G_{kg}$, thereby establishing a tight coupling between the vector space and the graph structure. This design enables the system to first retrieve semantically relevant textual fragments and subsequently exploit graph connectivity for contextual expansion and re-ranking.
\end{enumerate}

\begin{figure}
    \centering
    \includegraphics[width=0.8\linewidth]{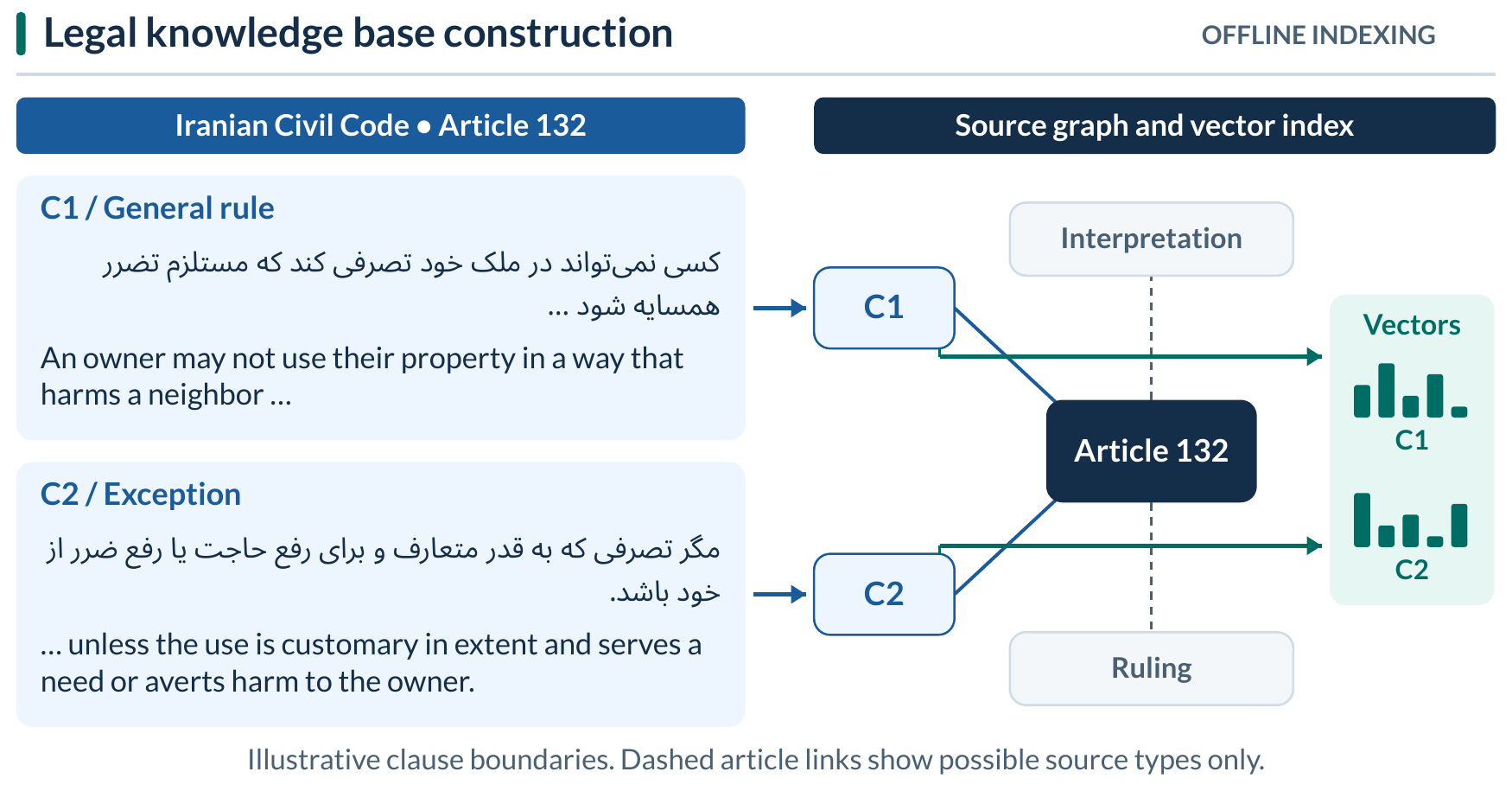}
    \caption{Illustrative segmentation of Article~132 into a general rule and an exception, with chunk-level indexing and links to the parent article. Dashed links indicate possible legal source types.}
    \label{fig:clarex-knowledge}
\end{figure}

Article~132 of the Iranian Civil Code illustrates the importance of preserving the connection between fine-grained evidence and its source (Figure~\ref{fig:clarex-knowledge}). The illustrative segmentation separates the general restriction on property use that harms a neighbor ($C_1$) from the exception concerning customary use that serves a need or averts harm to the owner ($C_2$). Each chunk is independently indexed and linked to the same parent article, allowing evidence retrieved from either clause to be associated with Article~132. The dashed links to interpretation and ruling nodes illustrate possible relation types in the knowledge graph; they do not assert the existence of specific associated documents.

Overall, the proposed Legal Knowledge Base combines symbolic legal structure with fine-grained semantic representations. The graph layer captures explicit legal entities and their relationships, while the textual and vector layers support high-resolution semantic access to the content of those entities. This hybrid organization is particularly suitable for legal retrieval and reasoning tasks, where both doctrinal structure and textual nuance must be jointly considered.

\subsection{Graph-based Experiential Memory}

A foundational challenge within Civil Law jurisdictions is the high level of abstraction inherent in statutory provisions. To bridge this gap without erroneously relying on case-law retrieval, CLAREX introduces the {Graph-based Experiential Memory} ($G_{exp}$), a structured representation of abstracted experiential knowledge derived from expert legal consultations.


\subsubsection{Graph Construction}

The foundation of our framework relies on constructing a structured, logic-driven knowledge graph that captures patterns of legal reasoning. We synthesize this graph using the training partition of a legal Q\&A dataset containing approximately 1,500 instances. Each instance includes a user query, a professional lawyer’s response, and explicit citations to the governing legal articles. To process this corpus, we employ the Gemma-3-27b-it Large Language Model (LLM) as the primary extraction engine.

\paragraph{Article-Centric Aggregation}
Rather than processing Q\&A pairs in isolated silos, the construction pipeline follows an article-centric paradigm. For any given target legal article, we aggregate all Q\&A pairs from the training set that cite it. Consequently, the LLM is provided with a concatenated prompt containing the canonical text of the legal article alongside its associated batch of Q\&A samples.

\paragraph{Collective Extraction Strategy}
A fundamental challenge in automated graph construction is the risk of extracting idiosyncratic or anecdotal rules from individual queries. To mitigate this, we introduce a \textit{Collective Extraction} strategy. By evaluating a batch of multiple Q\&A pairs simultaneously against the cited article, the LLM is constrained by a predefined schema to identify and extract recurrent inferential patterns. This holistic batch-processing enables the model to abstract stable, generalized logical heuristics that reflect the consensus of expert legal argumentation, aiming to reduce sample-specific artifacts and improve the consistency of the extracted patterns.

\paragraph{Subgraph Topology and Node Definitions}
The output of the collective extraction process is mapped into a predefined graph schema. Each extracted logical pattern is instantiated as a distinct subgraph representing a specific reasoning pathway. To accurately capture the nuances of legal application, these subgraphs are constructed using four specialized node types:

\begin{itemize}
\item \textbf{Abstract Context Node (ACN):} This node represents a generalized, high-level categorization of the user’s legal situation (e.g., ``Dispute over rental deposit''). It aggregates semantically similar queries, serving as the conceptual entry point for the reasoning chain.

\item \textbf{Application Node (AN):} This node delineates the concrete factual circumstances, criteria, or conditions that must be empirically satisfied within the given context to trigger a legal rule (e.g., ``Tenant has vacated the premises and caused no damages'').

\item \textbf{Legal Effect Node (LEN):} This node encapsulates the primary legal consequence, judicial outcome, or right stipulated by the article once the conditions of the Application Node are met (e.g., ``Landlord is obligated to return the full deposit'').

\item \textbf{Binding Constraint Node (BCN):} To model the strict boundaries of legal practice, each legal article is augmented with a BCN. This node formally encodes the indispensable prerequisites, procedural caveats, or mandatory limitations that lawyers consistently highlight. It represents constraints on legal applicability that must be assessed when interpreting the retrieved article. A retrieved BCN does not by itself establish that these constraints are satisfied.
\end{itemize}

\begin{figure}
    \centering
    \includegraphics[width=0.8\linewidth]{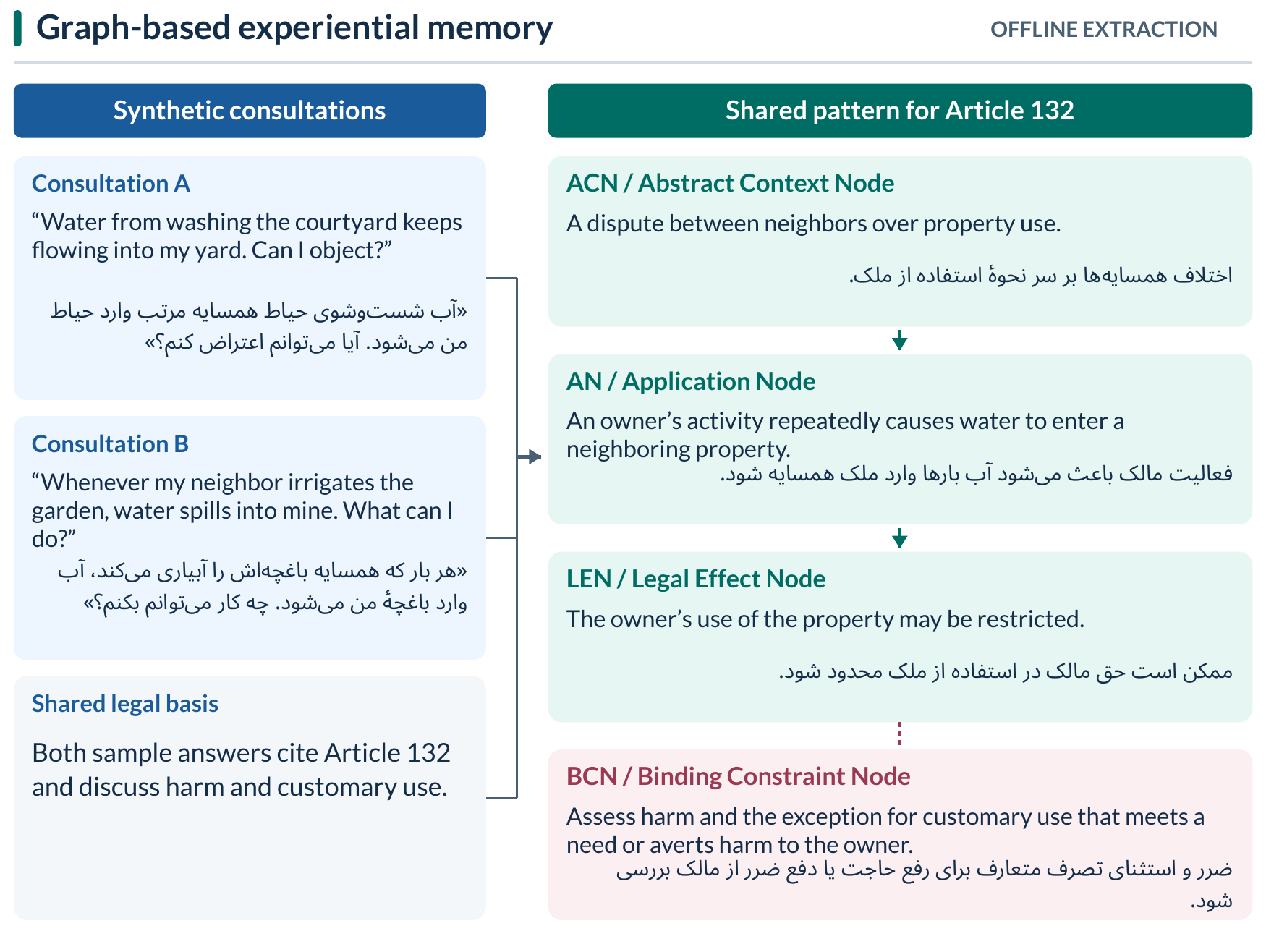}
    \caption{Collective extraction illustrated using two synthetic consultations associated with Article~132 and their shared ACN, AN, LEN, and BCN representations.}
    \label{fig:clarex-experience}
\end{figure}

Figure~\ref{fig:clarex-experience} illustrates collective extraction through two synthetic consultations associated with Article~132: repeated runoff from courtyard washing and water intrusion caused by garden irrigation. Despite their different surface descriptions, both illustrative answers cite the same article and discuss harm and customary use. The shared ACN captures a dispute between neighbors over property use, while the AN abstracts the recurring factual pattern of an owner's activity causing water to enter a neighboring property. The LEN expresses a possible restriction on property use, and the BCN records the need to assess harm and the statutory exception for customary use that serves a need or averts harm. This abstraction allows the balcony-washing query to match the shared pattern even though the specific activity differs from those in the example consultations. The synthetic consultations illustrate the extraction mechanism rather than constitute observed training samples.

\paragraph{Human-in-the-Loop Pipeline Validation}
To ensure the reliability of the constructed graph generation pipeline itself, we incorporate a human-in-the-loop verification mechanism. In this setting, a domain expert with formal legal training systematically evaluates a randomly selected subset of the graph construction workflow, including both intermediate generation steps and the resulting subgraph structures.

Specifically, samples are drawn at random from the pipeline outputs, and the expert assesses whether the transformation process from article–Q\&A inputs to graph-based representations preserves legal fidelity, logical consistency, and structural soundness. The evaluation focuses on the correctness of the extracted reasoning pathways and the appropriateness of node instantiations within the predefined schema.

This validation procedure is explicitly designed as a process-level quality control mechanism, with the aim of identifying legally inconsistent structures, sample-specific patterns, and spurious extractions. The expert feedback is used to assess the consistency of the extraction process and its alignment with professional legal interpretation standards.

\subsubsection{Experiential Memory Retrieval}

Once constructed, the Graph-based Experiential Memory serves both as an auxiliary reasoning memory and as a retrieval enhancement module during inference. Each node within $G_{exp}$ is embedded into a vector representation and stored in a parallel Experience VDB.
During retrieval, multi-perspective queries $\{q_1,$ $q_2,$ $\dots,$ $q_n\}$ are used to search the Experience VDB. Each query is independently encoded, and retrieval is performed over semantically relevant nodes stored in the Experience VDB. These retrieved nodes represent historically observed legal reasoning patterns and are used to guide the identification of applicable legal articles.

Integrating experience-driven signals from $G_{exp}$ with those from $G_{kg}$ is intended to improve retrieval effectiveness and support downstream reasoning. This enables the model to ground its decisions in formal legal provisions as well as empirically observed expert interpretations.

\subsection{Hybrid Retrieval and Query Routing}

Following query portfolio generation and graph construction, the retrieval phase aims to extract a high-recall set of candidate chunks from both VDBs. 

\textbf{Query Routing and Allocation:} Recognizing architectural disparities, the query portfolio is routed asymmetrically. The Knowledge Base VDB is searched using the entire query portfolio ($q_f$, multi-queries, and HyDE) to ensure exhaustive semantic evaluation. Conversely, the Experience VDB is searched exclusively with the multi-query set $\{q_1, \dots, q_n\}$, as their thematic focus naturally aligns with the abstract experiential nodes.

\textbf{Hybrid Search Mechanism:} Within each VDB, retrieval is executed using a hybrid scoring function that linearly combines dense and sparse signals. For a given query $q$ and chunk $c$, the relevance score is:
\begin{equation}
    S_{hybrid}(q, c) = \alpha \cdot S_{dense}(\mathbf{e}_q, \mathbf{e}_c) + (1 - \alpha) \cdot S_{sparse}(q, c)
\end{equation}
where $\alpha \in [0, 1]$ is a tunable hyperparameter. The outputs are two sets of retrieved nodes: $R_{kg}$ and $R_{exp}$.
\begin{figure}
    \centering
    \includegraphics[width=0.8\linewidth]{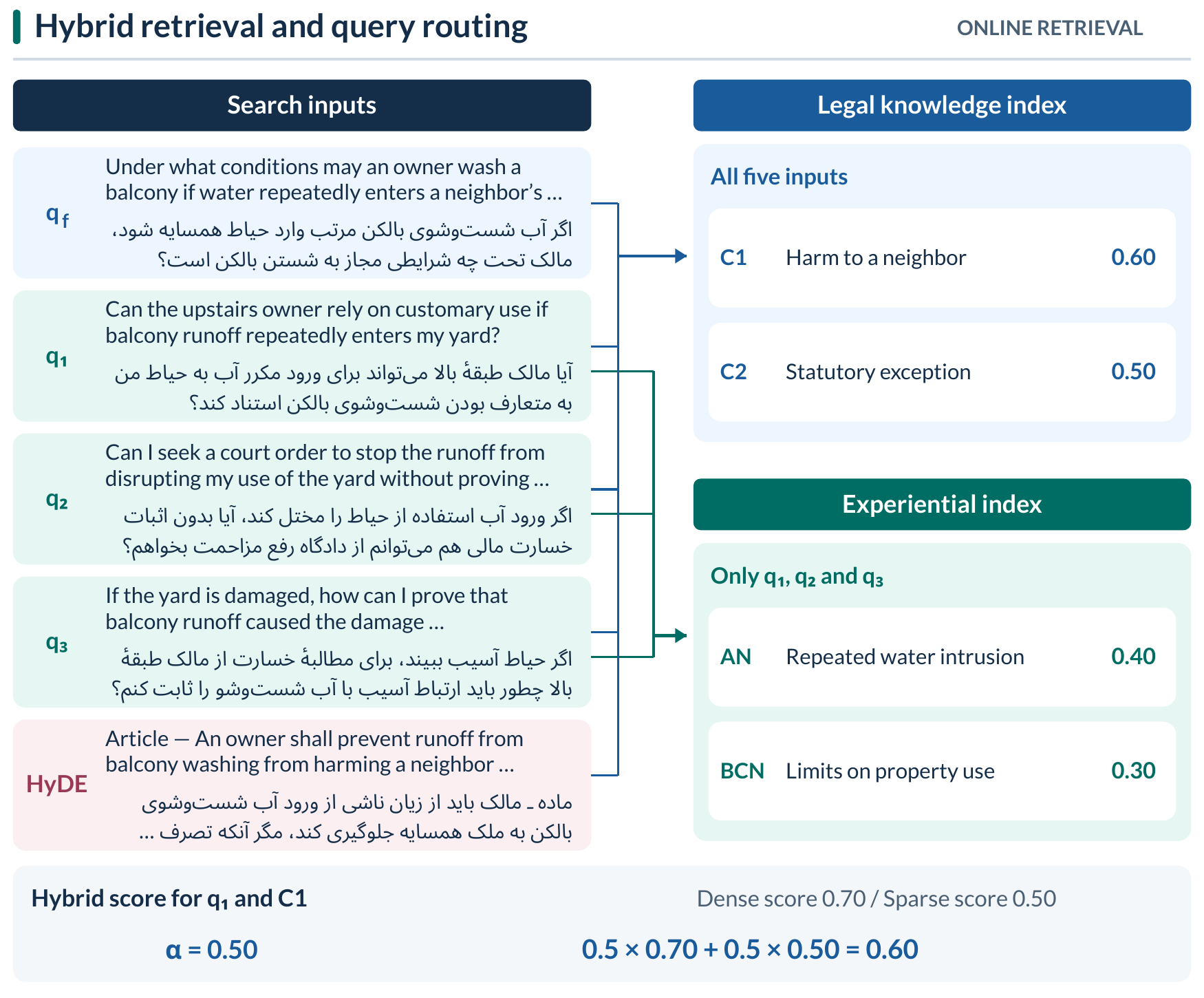}
    \caption{Asymmetric query routing and hybrid retrieval in the running example. All five inputs search the legal knowledge index, while only the three perspective queries search the experiential index. Scores are synthetic.}
    \label{fig:clarex-retrieval}
\end{figure}
Figure~\ref{fig:clarex-retrieval} illustrates the asymmetric routing of the five search inputs introduced in Figure~\ref{fig:clarex-queries}. The full portfolio searches the legal knowledge index, yielding illustrative scores of $0.60$ and $0.50$ for $C_1$ and $C_2$, respectively. Only $q_1$, $q_2$, and $q_3$ search the experiential index, where the AN describing repeated water intrusion and the BCN concerning limits on property use receive scores of $0.40$ and $0.30$. For example, with $\alpha=0.50$, dense and sparse scores of $0.70$ and $0.50$ for the pair $(q_1,C_1)$ yield $S_{hybrid}(q_1,C_1)=0.5(0.70)+0.5(0.50)=0.60$. These synthetic scores provide a continuous numerical example for the subsequent article-level aggregation.

\subsection{Dual Graph-based Re-ranking}
\label{subsec:rerank}
In the final stage of the retrieval pipeline, evidence obtained from the two complementary sources of knowledge is consolidated to produce the final ranking of candidate legal articles. The objective of this stage is to transform fine-grained chunk-level retrieval evidence into robust article-level relevance estimates and then combine the resulting signals across the two graphs.

\paragraph{Query-specific subgraph construction.}
Given the sets of retrieved nodes from the legal knowledge graph and the experiential graph, denoted by $R_{kg}$ and $R_{exp}$, respectively, we construct two query-specific subgraphs. Each subgraph contains the retrieved textual chunk nodes, their associated parent legal article nodes, and, when applicable, intermediate bridging nodes that preserve the local structural context of the evidence. This procedure enables the re-ranking module to reason not only over isolated retrieved chunks, but also over their attachment to higher-level legal entities.

\paragraph{Graph-aware evidence aggregation across dual representations.}

For each retrieved textual chunk node $c$, we aggregate the supporting evidence obtained from both the Legal Knowledge graph and the experiential graph. In the proposed framework, retrieved textual chunks are connected to three types of parent legal entity nodes: Article Nodes, Doctrine/Interpretation Nodes, and Ruling Nodes. Each retrieved chunk is associated with its corresponding parent entity through an explicit parent relation.

Let
\begin{equation}
E_{kg}(c)=\{c_i \mid c_i \in R_{kg},\; \mathrm{parent}(c_i)=\mathrm{parent}(c)\}
\end{equation}
denote the set of evidence chunks retrieved from the graph that are associated with the same parent legal entity as chunk node $c$. Similarly,
\begin{equation}
E_{exp}(A)=\{c_j \mid c_j \in R_{exp},\; \mathrm{parent}(c_j)=\mathrm{parent}(c)\}
\end{equation}
represents the corresponding evidence chunks retrieved from the experiential graph.

Although retrieved chunks provide the primary semantic evidence, legal reasoning often requires considering the structural relationships among connected legal entities. In particular, rulings and legal interpretations are linked to one or more article nodes through explicit relations in the graph representation. Therefore, instead of treating retrieved chunks as isolated evidence units, we construct a query-specific subgraph that incorporates the parent legal entities of retrieved chunks as well as the related article nodes reachable through the graph structure.

Let $\mathcal{P}(c)$ denote the set of parent legal entity nodes associated with the retrieved chunk node $c$. The set of article nodes connected to these parent entities within two graph hops is defined as:
\begin{equation}
\mathcal{N}_{2}(A)=
\{v \mid v\in V_{article}, \exists u\in \mathcal{P}(c):
d(u,v)\leq2\}
\label{eq:n2_definition}
\end{equation}
where $V_{article}$ represents the set of article nodes and $d(u,v)$ denotes the shortest path distance between nodes $u$ and $v$ in the constructed graph representation.

The query-specific subgraph associated with chunk node $c$ is represented as:
\begin{equation}
G_A=(V_c,E_c)
\label{eq:legal_subgraph}
\end{equation}
where the node set is defined as:
\begin{equation}
V_c=\mathcal{P}(c)\cup \mathcal{N}_{2}(c)\cup E(A)
\end{equation}
and the edge set contains all relations from the original graph structure that connect the selected nodes:
\begin{equation}
E_c=\{(u,v)\in E_G \mid u,v\in V_c\}
\end{equation}
where $E_G$ denotes the set of edges in the corresponding graph representation.

The complete evidence set associated with chunk node $A$ is obtained by integrating evidence from both retrieval sources:
\begin{equation}
E(c)=E_{kg}(c)\cup E_{exp}(c)
\label{eq:evidence_set}
\end{equation}

This formulation enables the re-ranking module to exploit both semantic evidence from retrieved textual chunks and structural information captured by the graph representation. Specifically, the final ranking stage is performed only over article nodes, while the evidence aggregation process incorporates retrieved chunks, their associated legal entities, and the connected statutory articles. Each evidence chunk $c_i \in E(A)$ is associated with a query-dependent similarity score:
\begin{equation}
S_{sim}(c_i,q)
\end{equation}
where $q$ is a search query. The final relevance score of article $A$ is then computed by applying an aggregation function over the similarity scores of all evidence chunks in $E(A)$.

\subparagraph{(1) Maximum-score aggregation.}
A simple strategy is to assign each article the highest similarity score among its supporting chunks:
\begin{equation}
S_{\max}(A) = \max_{c_i \in E(A)} S_{sim}(c_i, q)
\end{equation}
This formulation emphasizes the single strongest supporting evidence and is suitable when one highly relevant chunk is sufficient to justify article relevance.

\subparagraph{(2) Sum-score aggregation.}
To account for the cumulative contribution of multiple supporting chunks, we also consider a sum-based aggregation:
\begin{equation}
S_{\sum}(A)=\sum_{c_i \in E(A)} S_{sim}(c_i,q).
\end{equation}

This approach rewards articles supported by several moderately relevant fragments, but may also favor articles with many low-quality matches.

\subparagraph{(3) Softmax-based aggregation.}
To balance between the max and sum behaviors, we employ a softmax-style evidence fusion:
\begin{equation}
S_{\mathrm{soft}}(A) = \log \left( \sum_{c_i \in E(A)} \exp(S_{sim}(c_i, q)) \right)
\end{equation}
This formulation is dominated by highly relevant chunks while still allowing multiple pieces of evidence to contribute smoothly to the final article score.

\subparagraph{(4) Bayesian evidence fusion.}
We additionally consider a noisy-OR aggregation of bounded evidence scores. Let $p_i = S_{sim}(c_i, q)$, with $p_i \in [0,1]$. If these scores are calibrated relevance probabilities and the evidence events are independent, the probability that at least one supporting item is relevant is given by
\begin{equation}
S_{\mathrm{bayes}}(A) = 1 - \prod_{c_i \in E(A)} (1 - p_i)
\end{equation}
Without these assumptions, the expression is used as a monotonic evidence-fusion score rather than a calibrated probability. Correlated evidence may inflate the resulting score.

\subparagraph{(5) Robust count-aware mean aggregation.}
To obtain an article-level relevance score that is robust to noisy evidence chunks while explicitly considering the amount of retrieved evidence, we define a count-aware aggregation strategy based on a trimmed mean and an evidence quantity term:
\begin{equation}
\begin{aligned}
S_{\mathrm{robust}}(A) &=
\mathrm{TrimMean}\Big(
\{S_{sim}(c_i, q)\}_{c_i \in E(A)}
\Big) \\
&\quad + |E(A)| \cdot \lambda
\end{aligned}
\end{equation}
where $|E(A)|$ represents the number of retrieved evidence chunks associated with article $A$, and $\lambda$ controls the contribution of evidence quantity to the final score. The trimmed mean reduces the influence of anomalous or weakly relevant chunks by aggregating the central tendency of similarity scores, while the count-aware term rewards articles supported by a larger amount of retrieved evidence. This formulation balances evidence quality and evidence coverage during article-level ranking.
\subparagraph{(6) Evidence-count-only aggregation.}
As a purely structural baseline, we also consider a strategy that ignores similarity magnitudes and relies only on the number of supporting chunks:
\begin{equation}
S_{\mathrm{count}}(A) = |E(A)|
\end{equation}
This variant evaluates whether retrieval density alone can serve as a useful relevance signal.

\paragraph{Final ranking.}
After computing the article score using one of the above aggregation functions, all candidate articles are sorted in descending order of their final scores:
\begin{equation}
A_1, A_2, \dots, A_m \quad \text{s.t.} \quad
S(A_1) \geq S(A_2) \geq \dots \geq S(A_m)
\end{equation}
The resulting ranked list is then used as the re-ranked output of the dual-graph retrieval stage.

\begin{figure}
    \centering
    \includegraphics[width=0.8\linewidth]{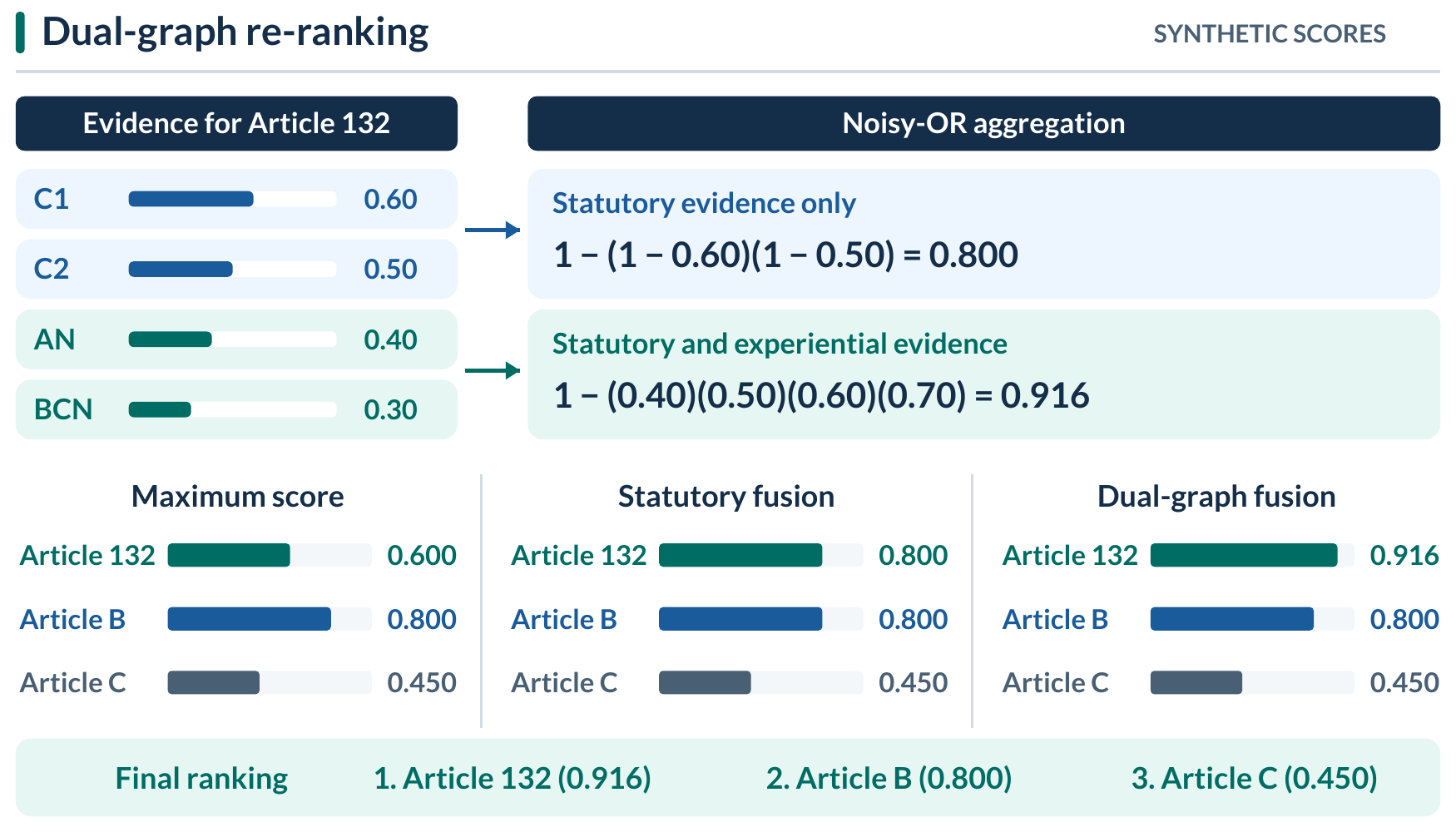}
    \caption{Illustrative article-level re-ranking through the aggregation of query-dependent evidence similarity scores using maximum-score aggregation, statutory-only noisy-OR fusion, and dual-graph noisy-OR fusion. All input similarity scores are synthetic.}
    \label{fig:clarex-ranking}
\end{figure}

Figure~\ref{fig:clarex-ranking} continues the numerical example from Figure~\ref{fig:clarex-retrieval} and illustrates Bayesian-style (noisy-OR) evidence fusion. The input scores represent the query-dependent similarity scores $S_{\mathrm{sim}}(c_i,q)$ obtained during the preceding hybrid retrieval stage. Specifically, the statutory chunks C1 and C2 associated with Article~132 have similarity scores of $0.60$ and $0.50$, respectively, while the supporting experiential AN and BCN have similarity scores of $0.40$ and $0.30$, respectively. These scores quantify the similarity between the search inputs and the textual content of the corresponding evidence items.

Under maximum-score aggregation, Article~132 receives an article-level relevance score of $0.600$ and ranks below the illustrative competitor Article~B ($0.800$). Aggregating only the similarity scores of its statutory evidence using noisy-OR yields $1-(1-0.60)(1-0.50)=0.800$, tying Article~B. Incorporating the similarity scores of the supporting experiential evidence yields $1-(1-0.60)(1-0.50)(1-0.40)(1-0.30)=0.916$, placing Article~132 above Article~B ($0.800$) and Article~C ($0.450$).
The competitor article-level scores are held fixed for illustration. All input similarity scores are synthetic, and the resulting article-level relevance scores demonstrate the behavior of the evidence aggregation function rather than empirical retrieval performance or calibrated relevance probabilities.

\section{Experiments and Results}
\label{sec:results}
This section evaluates the proposed Graph-Augmented Multi-Agent Retrieval framework from both retrieval and downstream reasoning perspectives. We first describe the benchmark dataset, evaluation protocol, and . All experiments were conducted on a workstation equipped with a single NVIDIA RTX A6000 GPU. The proposed framework uses Gemma-3-27B-it \cite{team2025kimi} as the primary large language model for legal terminology expansion, query reformulation, graph construction, and reasoning-related operations, while dense vector representations are generated using the Jina-v3 embedding model \cite{sturua2024jina}. To ensure a fair comparison, all competing retrieval approaches were evaluated under identical experimental conditions. Subsequently, we compare the proposed framework against representative legal retrieval baselines, analyze its behavior across different levels of legal complexity, and finally investigate the impact of retrieval quality on downstream legal reasoning tasks.

\subsection{Benchmark Dataset}
\label{subsec:benchmark_dataset}

We evaluate CLAREX on the legal article retrieval task using
TUSI-Bench~\cite{karimi2026tusi}, a Persian-language benchmark for
question answering in Iranian law. The benchmark provides a legal corpus
and two evaluation tasks: TUSI-QA, which comprises real-world legal
consultations, and TUSI-Bar, which comprises multiple-choice questions
from the Iranian Bar Examination. Our article retrieval evaluation uses
the legal corpus and TUSI-QA.

The legal corpus contains 7,261 statutory articles, together with
legal commentaries, doctrinal interpretations, and Supreme Court
unification rulings. The accompanying knowledge graph records explicit
relations among these legal sources. We use the corpus and its relations
as the foundation for the Legal Knowledge Base described in
Section~\ref{sec:methology}.

TUSI-QA contains 1,999 consultations. Each instance pairs a user's
question with a lawyer's response and identifies the statutory articles
cited in support of that response. We use the published split of
1,490 training instances and 509 test instances. We construct the
Graph-based Experiential Memory exclusively from the training
consultations by grouping them according to the articles they cite.
At evaluation time, each test question serves as a retrieval query,
and its cited articles form the reference set against which we evaluate
the final article ranking.

Each test question is associated with one, two, or three reference
articles. We report retrieval performance over the full test set and
separately for each of these three groups. This breakdown shows how
well CLAREX recovers the supporting provisions when a question has
multiple reference articles, including cases in which retrieving a
single relevant article leaves the reference set only partially covered.

\subsection{Evaluation Metrics}

To provide a comprehensive assessment of the proposed framework, we evaluate both retrieval effectiveness and downstream legal reasoning performance. Retrieval quality is measured using five widely adopted information retrieval metrics, each capturing a complementary aspect of ranking performance. For all retrieval metrics, higher values indicate better performance. In the retrieval setting, relevance is defined at the legal article level, where $r_i^q \in \{0,1\}$ indicates whether the article retrieved at rank $i$ is relevant to question $q$.

\paragraph{Precision@k.}
Precision@k measures the proportion of relevant legal articles among the top-$k$ retrieved results, reflecting the ability of the retrieval system to retrieve accurate evidence. It is defined as:
\begin{equation}
\mathrm{Precision}_q@k
=
\frac{1}{k}
\sum_{i=1}^{k}
r_i^q,
\end{equation}
where $r_i^q$ denotes the relevance label of the article retrieved at rank $i$ for query $q$.

\paragraph{Recall@k.}
Recall@k measures the proportion of all relevant legal articles that are successfully retrieved within the top-$k$ candidates:
\begin{equation}
\mathrm{Recall}_q@k
=
\frac{\sum_{i=1}^{k}\mathbf{1}(r_i^q = 1)}
{|R_q|},
\end{equation}
where $R_q$ denotes the set of relevant legal articles for query $q$. Recall is particularly important in legal retrieval, as failing to retrieve a relevant statute may lead to incomplete or incorrect legal reasoning despite the presence of other relevant evidence.

\paragraph{NDCG@k.}
Normalized Discounted Cumulative Gain (NDCG@k) evaluates ranking quality while assigning greater importance to relevant articles appearing at higher ranks. It is computed as
\begin{equation}
\mathrm{DCG}_q@k
=
\sum_{i=1}^{k}
\frac{2^{r_i^q}-1}
{\log_2(i+1)},
\end{equation}
\begin{equation}
\mathrm{NDCG}_q@k
=
\frac{\mathrm{DCG}_q@k}
{\mathrm{IDCG}_q@k},
\end{equation}
where $\mathrm{IDCG}_q@k$ denotes the maximum attainable DCG obtained from the ideal ranking for query $q$.

\paragraph{MRR@k.}
Mean Reciprocal Rank (MRR@k) evaluates how early the first relevant legal article appears in the ranked list, which directly influences the effectiveness of downstream reasoning models. For each query, the reciprocal rank is defined as
\begin{equation}
RR_q@k =
\begin{cases}
\dfrac{1}{\mathrm{rank}_q}, & \mathrm{rank}_q \leq k,\\
0, & \text{otherwise},
\end{cases}
\end{equation}
where $\mathrm{rank}_q$ is the rank position of the first relevant article for query $q$. MRR@k is then computed by averaging reciprocal ranks over all evaluation queries:
\begin{equation}
\mathrm{MRR@}k
=
\frac{1}{|Q|}
\sum_{q \in Q}
RR_q@k,
\end{equation}
where $Q$ denotes the set of evaluation queries.

\paragraph{MAP@k.}
Mean Average Precision (MAP@k) evaluates ranking quality by considering both the number and positions of relevant retrieved articles. For a query $q$, the Average Precision at rank $k$ is defined as
\begin{equation}
\mathrm{AP}_q@k =
\frac{1}{|R_q|}
\sum_{i=1}^{k}
\mathrm{Precision}_q@i
\times
\mathbb{1}(r_i^q=1),
\end{equation}
where $R_q$ denotes the set of relevant articles for query $q$, $r_i^q$ indicates whether the article at rank $i$ is relevant, and $\mathrm{Precision}_q@i$ represents the precision among the top-$i$ retrieved articles. MAP@k is then computed by averaging AP over all queries:
\begin{equation}
\mathrm{MAP@}k =
\frac{1}{|Q|}
\sum_{q \in Q}
\mathrm{AP}_q@k .
\end{equation}

\paragraph{Downstream Reasoning Evaluation.}
Beyond retrieval effectiveness, we assess the impact of the proposed framework on downstream legal reasoning using a multiple-choice bar examination benchmark. Performance is reported using classification accuracy, defined as
\begin{equation}
\mathrm{Accuracy}
=
\frac{N_{\mathrm{correct}}}
{N_{\mathrm{total}}},
\end{equation}
where $N_{\mathrm{correct}}$ and $N_{\mathrm{total}}$ denote the numbers of correctly answered and total examination questions, respectively.

\subsection{Retrieval Performance Analysis}

\begin{table}
\centering
\caption{Overall retrieval performance comparison (\%). Best results are shown in bold.}
\label{tab:retrieval_comparison}

\resizebox{0.95\textwidth}{!}{
\begin{tabular}{lccccc}
\toprule
Method & P@5 (\%) & R@5 (\%) & NDCG@5 (\%) & MRR@5 (\%) & MAP@5 (\%) \\
\midrule
LegisSearch \cite{Colombo2025} & 7.3 & 30.4 & 23.6 & 23.3 & 20.4 \\
Vanilla RAG \cite{lewis2020retrieval} & 9.2 & 38.6 & 31.8 & 32.1 & 28.3 \\
HyDE \cite{gao2023precise} & 9.0 & 37.8 & 31.1 & 31.6 & 27.5 \\
Reasoning-Focused Legal Retrieval \cite{zheng2025reasoning} & 11.0 & 46.6 & 39.1 & 39.2 & 35.3 \\
CBR-RAG \cite{wiratunga2024cbr} & 13.2 & 53.8 & 43.2 & 41.2 & 38.6 \\
\midrule
CLAREX & \textbf{17.0} & \textbf{66.6} & \textbf{54.7} & \textbf{54.9} & \textbf{48.6} \\
\bottomrule
\end{tabular}
}
\end{table}

\begin{figure}
    \centering
    \includegraphics[width=0.85\linewidth]{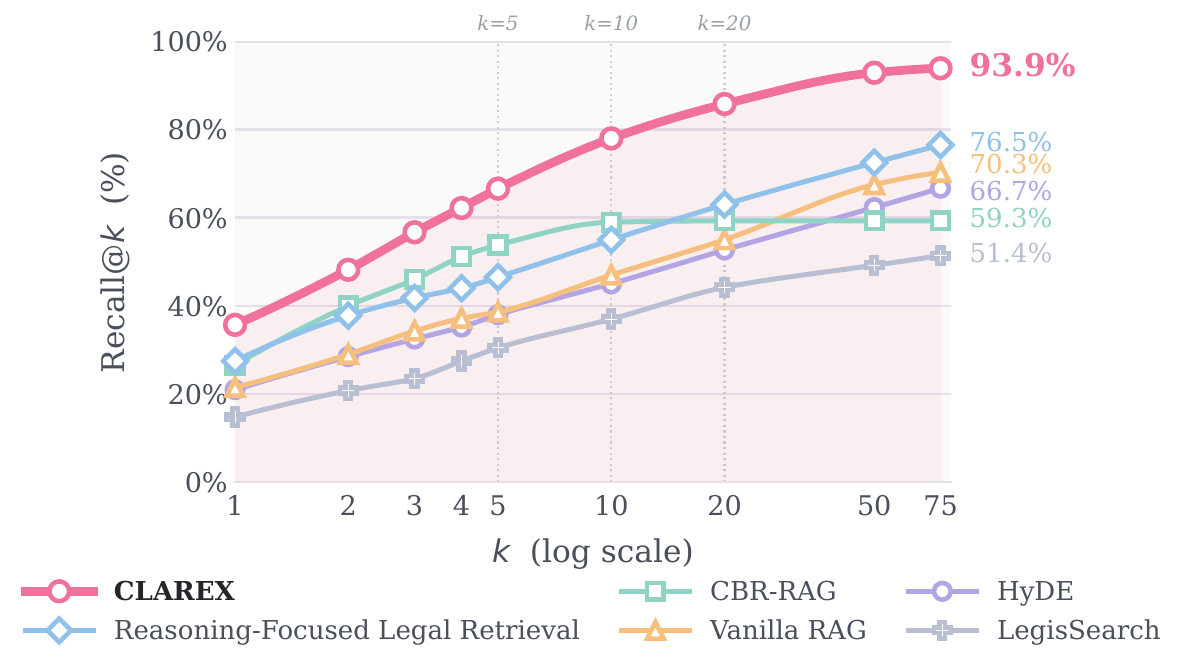}
    \caption{Overall recall performance comparison across different retrieval depths ($k$). The proposed method consistently outperforms the baselines.}
    \label{fig:line_recall_overall}
\end{figure}

To evaluate the effectiveness of the proposed framework, we compare it against five representative retrieval approaches that reflect different strategies for legal information retrieval. Vanilla RAG \cite{lewis2020retrieval} serves as the standard semantic retrieval baseline, where relevant legal articles are retrieved directly from a vector database based on embedding similarity. HyDE \cite{gao2023precise} improves this process through query expansion by generating a hypothetical answer document and using it as an enriched retrieval query. \textbf{Reasoning-Focused Legal Retrieval} \cite{zheng2025reasoning} further extends this idea by incorporating LLM-generated reasoning traces into the retrieval process, allowing the search to be guided by legal reasoning steps rather than the original query alone.

A different retrieval paradigm is represented by CBR-RAG \cite{wiratunga2024cbr}, which adopts a case-based reasoning strategy. Instead of retrieving statutory provisions directly, it first retrieves legally similar cases and then utilizes the information contained in those cases to support legal article retrieval. Similarity between cases is computed using a weighted combination of query similarity, answer similarity, and topical similarity.

Finally, LegisSearch \cite{Colombo2025} represents a graph-based legal retrieval framework. Candidate legal provisions are first filtered according to their topical relevance, thereby restricting retrieval to a topic-specific subgraph. The final ranking is then computed by combining semantic similarity scores with graph-based relationships among legal provisions and their associated articles.

Table~\ref{tab:retrieval_comparison} reports the overall retrieval performance of all methods. The results demonstrate that the proposed framework consistently achieves the strongest performance across all retrieval metrics and evaluation depths. Among the competing methods, CBR-RAG provides the strongest overall baseline. Nevertheless, the proposed framework improves Recall@5 from 53.8\% to 66.6\%, corresponding to an absolute gain of 12.8 percentage points. Similar improvements are observed for NDCG@5, which increases from 43.2\% to 54.7\%, and MAP@5, which rises from 38.6\% to 48.6\%.

\begin{figure}
    \centering
    \includegraphics[width=\linewidth]{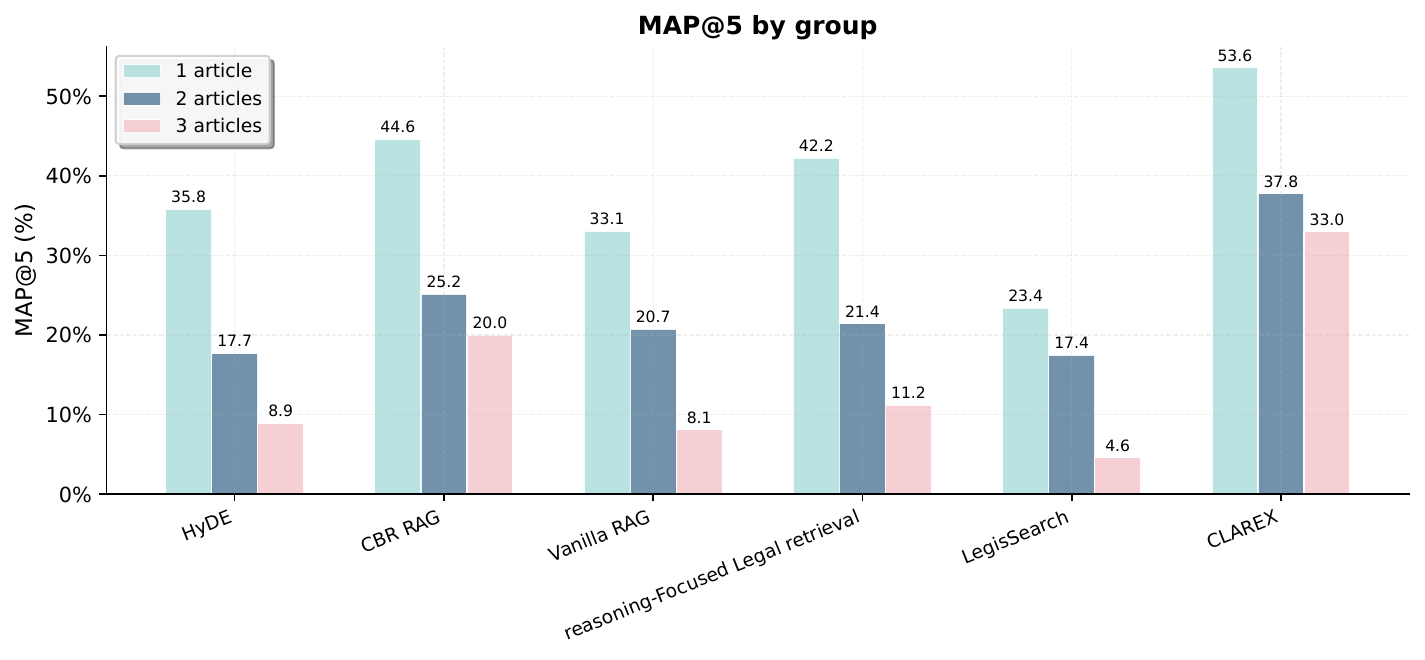}
    \caption{MAP@5 across different query complexity levels.}
    \label{fig:complexity_metrics}
\end{figure}

Although Reasoning-Focused Legal Retrieval improves query--statute alignment through reasoning-based enrichment, it remains limited by its text-only nature and reliance on a single query representation. Therefore, its effectiveness may decrease in complex legal scenarios involving multiple interacting provisions and diverse interpretative perspectives.

The relatively weaker performance of CBR-RAG may stem from its assumption that factually similar cases are governed by the same statutory provisions. However, subtle differences in facts, exceptions, or legal interpretation can lead to different applicable articles despite similar case narratives, causing retrieval errors to propagate directly to the final recommendations. In addition, the effectiveness of the approach strongly depends on the breadth and representativeness of the retrieved case base. Without sufficiently comprehensive coverage of legal scenarios in the underlying examples, its ability to generalize to unseen or less common cases becomes limited.

The lower performance of LegisSearch can be attributed to several factors. First, its ranking mechanism combines the similarity between the query and the target provision with only the maximum similarity observed among neighboring textual nodes. However, as further discussed in Section \ref{subsec:ablation}, relying solely on the strongest neighboring signal may fail to fully exploit the information encoded in the legal graph, whereas incorporating broader neighborhood evidence can provide more effective ranking. Second, the initial filtering stage may inadvertently exclude relevant provisions before ranking. In our benchmark on Iranian statutory law, LLM-based filtering was unable to consistently identify the appropriate candidate provisions, suggesting that current models, at least in this domain, have not yet achieved sufficient accuracy for such a critical pruning step. Finally, expanding the retrieval query with additional terms alone appears insufficient to bridge the gap between users' legal questions and the language of statutory texts, thereby limiting the effectiveness of the overall retrieval process.

Based on the results illustrated in Figure~\ref{fig:line_recall_overall}, the superiority of the proposed approach becomes even more evident at larger retrieval depths. The framework achieves Recall@10 and Recall@50 values of 78.0\% and 92.9\%, respectively, demonstrating its ability to recover nearly all relevant legal articles while maintaining strong ranking quality. Such behavior is particularly desirable in legal applications, where failing to retrieve a relevant statute may result in incomplete legal analysis.

To further evaluate the robustness of the proposed approach, we analyze retrieval performance across varying levels of query complexity by grouping questions according to the number of relevant legal articles (one, two, and three). Figure~\ref{fig:complexity_metrics} reports MAP@5 results, while additional metrics are provided in the Appendix\ref{appendix:complexity_analysis}.

Overall, performance declines for all methods as query complexity increases, reflecting the greater difficulty of identifying and ranking multiple interacting statutory provisions. Such scenarios require the retrieval system to jointly capture several relevant articles, rather than a single dominant provision.

For single-article queries, the proposed framework achieves the highest MAP@5 of 53.6\%, indicating its effectiveness in bridging the lexical and conceptual gap between user queries and statutory language in simpler settings.

A similar advantage is observed for two-article queries, where the proposed method reaches 37.8\%, compared to 25.2\% and 21.4\% for the strongest baselines. The widening gap suggests that competing approaches struggle to jointly retrieve and prioritize multiple relevant provisions.

In the most complex setting (three relevant articles), the proposed framework maintains the best performance, achieving 33.0\% MAP@5 and 44.7\% Recall@5, substantially outperforming CBR-RAG (20.0\%, 28.7\%) and Reasoning-Focused Legal Retrieval (11.2\%, 17.0\%). Although all methods degrade with increasing complexity, the proposed framework exhibits a noticeably slower decline.

Importantly, the performance gap consistently widens\allowbreak{} as task complexity increases, highlighting the limitations of methods relying on textual similarity, reasoning augmentation, or local graph signals in capturing dependencies among multiple statutory provisions. In contrast, the proposed framework maintains more stable retrieval quality under multi-provision scenarios, demonstrating stronger robustness in conditions that better reflect real-world legal reasoning.

\subsection{Impact on Downstream Legal Reasoning}

While retrieval metrics provide a direct measure of article ranking quality, the ultimate objective of legal retrieval systems is to improve downstream legal reasoning and decision-making. To evaluate this aspect, we assess the effect of retrieval quality on the multiple-choice bar examination benchmark.

We compare three experimental settings: direct question answering without retrieval, conventional retrieval-augmented generation using a standard semantic retriever \cite{lewis2020retrieval}, and CLAREX.

Table~\ref{tab:downstream_accuracy} reports the resulting accuracies.
The results demonstrate a clear relationship between retrieval quality and downstream legal reasoning performance. Incorporating retrieval consistently improves performance compared with direct question answering, while the proposed retrieval framework achieves the highest overall accuracy. These findings indicate that the retrieved legal evidence is not only more relevant from an information retrieval perspective but also more useful for supporting legal reasoning and decision-making processes.

\begin{table}
\centering
\caption{Impact of retrieval quality on downstream bar exam performance (Accuracy in \%).}
\label{tab:downstream_accuracy}
\small
\begin{tabular}{lc}
\toprule
\textbf{Method} & \textbf{Accuracy (\%)} \\
\midrule
Gemma3 27B 4bit \cite{team2025kimi} & 33.0 \\
Gemma3 27B 4bit + RAG \cite{lewis2020retrieval} & 36.8 \\
Gemma3 27B 4bit + Structure-Aware Legal RAG \cite{karimi2026tusi} & 37.7 \\
Gemma3 27B 4bit + CLAREX  & \textbf{40.0} \\
\bottomrule
\end{tabular}
\end{table}

\begin{table}
\centering
\setlength{\tabcolsep}{6pt}
\caption{Ablation study on the proposed framework (\%). Best results are shown in bold.}
\label{tab:ablation_overall}
\small
\resizebox{\linewidth}{!}{%
\begin{tabular}{lccccc}
\toprule
Configuration & P@5 (\%) & R@5 (\%) & NDCG@5 (\%) & MRR@5 (\%) & MAP@5 (\%) \\
\midrule
Full Model & \textbf{17.0} & 66.6 & \textbf{54.7} & \textbf{54.9} & \textbf{48.6} \\
w/o Unification Rulings & \textbf{17.0} & \textbf{66.7} & 54.7 & 54.8 & 48.5 \\
w/o Experiential Memory Graph & 13.0 & 54.2 & 44.9 & 46.3 & 40.3 \\
w/o HyDE Generation & 16.9 & 66.3 & 53.3 & 53.5 & 46.8 \\
w/o Query Reformulation Agent & 14.6 & 56.3 & 44.0 & 44.2 & 37.8 \\
w/o Legal Terminology Expansion & 16.2 & 63.5 & 50.8 & 51.0 & 44.5 \\
w/o Doctrinal Interpretation Layer & 16.1 & 63.0 & 50.6 & 50.8 & 44.4 \\
w/o Dual Graph Re-ranking & 7.5 & 30.8 & 23.6 & 24.5 & 20.1 \\
\bottomrule
\end{tabular}
}
\end{table}

\begin{figure}
\centering
\includegraphics[width=1\textwidth]{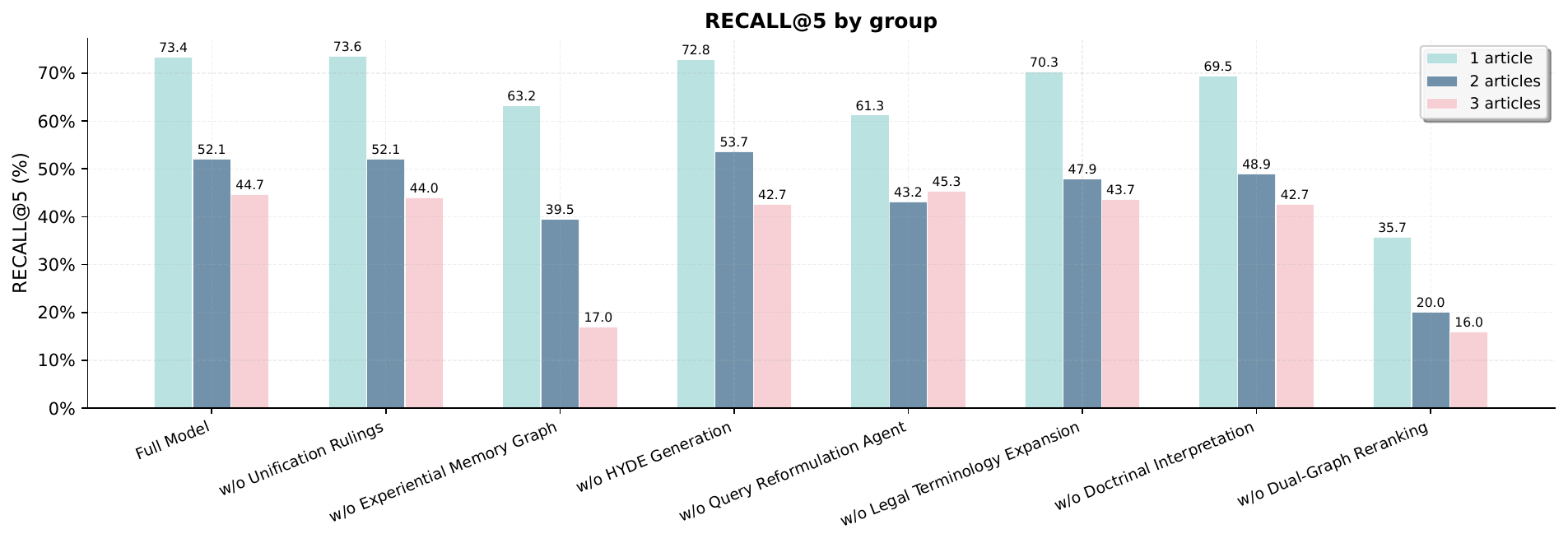}
\caption{Impact of individual framework components on Recall@5 across different levels of legal query complexity. Each group represents queries requiring retrieval of one, two, or three relevant articles.}
\label{fig:ablation_complexity}
\end{figure}

\subsection{Ablation Study}
\label{subsec:ablation}
To better understand the contribution of each component within the proposed framework, we conduct an ablation study by systematically removing individual modules while keeping the remainder of the architecture unchanged. For each ablated variant, the retrieval pipeline is re-executed under identical experimental settings, allowing us to isolate the effect of each component on retrieval quality.

Table~\ref{tab:ablation_overall} summarizes the overall retrieval performance of the full framework and its ablated variants. The evaluated components include the Legal Terminology Expansion Agent, Query Reformulation Agent, HyDE generation module, Graph-Based Experiential Memory, doctrinal interpretation resources, unification rulings, and the Dual Graph-based Re-ranking mechanism.

The results indicate that the various components contribute differently to the overall effectiveness of the framework. The largest performance degradation is observed when the Dual Graph-based Re-ranking module is removed. In this setting, Recall@5 decreases from 66.6\% to 30.8\%, while NDCG@5 drops from 54.7\% to 23.6\%. This substantial decline highlights the central role of graph-aware evidence aggregation in transforming chunk-level retrieval results into accurate article-level rankings.

It is important to note that removing the graph re-ranking module does not imply the absence of a ranking stage. Since the proposed framework retrieves evidence from multiple heterogeneous sources, a replacement ranking mechanism is required to merge and order the retrieved candidates. Therefore, in the \textit{w/o Dual Graph Re-ranking} configuration, the proposed graph-based ranking strategy is replaced with the BGE-M3 re-ranker \cite{chen2024m3}, which has previously demonstrated strong performance on Persian retrieval and re-ranking tasks\cite{zinvandi2025famteb}. Consequently, the observed performance gap reflects the benefit of graph-aware ranking rather than the absence of re-ranking altogether.

Interestingly, despite the strong performance of BGE-M3 as a semantic re-ranker, the graph-based ranking mechanism substantially outperforms it across all evaluation metrics. This finding suggests that semantic relevance alone is insufficient for legal retrieval, where structural relationships among legal provisions, interpretations, rulings, and experiential evidence provide critical contextual information that cannot be captured through pairwise query-document matching alone.

Removing the Graph-Based Experiential Memory results in a consistent and substantial degradation across all evaluation metrics. In particular, Recall@5 drops from 66.6\% to 54.2\%, and MAP@5 decreases from 48.6\% to 40.3\%, indicating that a significant portion of relevant legal knowledge cannot be recovered when the structured memory component is removed. This provides strong evidence that historical legal consultation trajectories encode informative signals that are not present in statutory text or directly observable case content.

\begin{figure}
\centering
\includegraphics[width=0.75\textwidth]{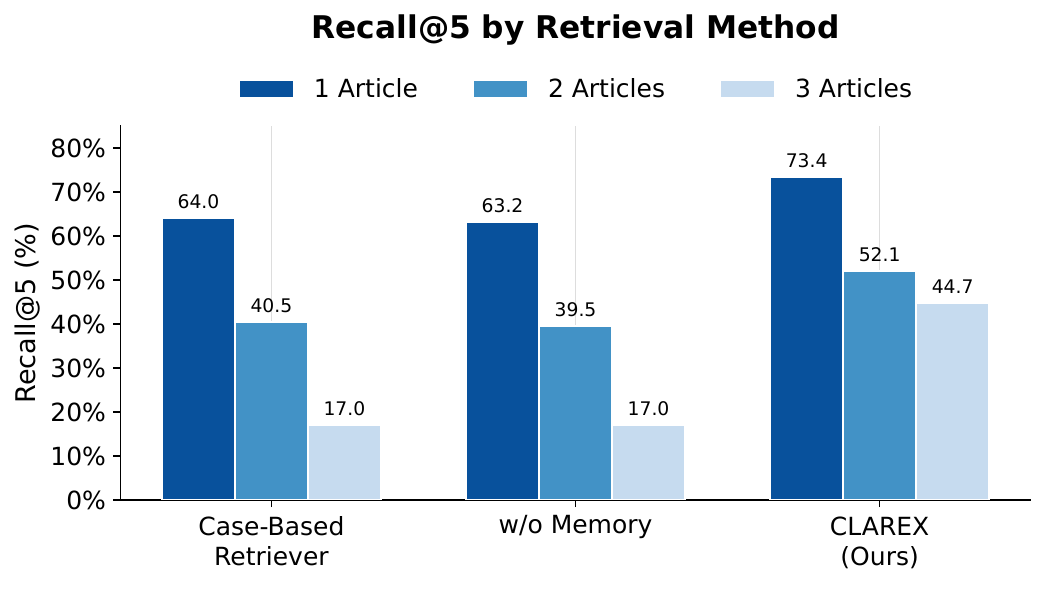}
\caption{Comprehensive comparison of retrieval performance across all settings, including (i) no memory (baseline), (ii) standard case-level retriever, and (iii) the proposed Graph-Based Experiential Memory.}
\label{fig:graph_instead_case_grouped_bars_recall}
\end{figure}

In contrast, replacing the graph-based memory with a standard case-level retriever provides only limited improvements over the no-memory setting across the three query complexity levels. As shown in Figure~\ref{fig:graph_instead_case_grouped_bars_recall}, the performance gain remains marginal in all settings, with the most challenging three-article queries showing almost no improvement. For the remaining complexity levels, the observed improvements are small and do not exceed approximately one percentage point. These results indicate that retrieving similar past cases alone provides limited support for improving reasoning performance, whereas leveraging structured graph-based memory is more effective for capturing and utilizing relevant historical evidence.

These limited gains can be attributed to the inherent noise and variability in historical legal cases, where semantically similar cases may differ in subtle but decisive legal details. In addition, past consultations often contain subjective expert judgments and inconsistencies, which further reduce the reliability of flat retrieval. The proposed graph-based formulation mitigates these issues by aggregating related cases into structured relational representations, effectively denoising the memory and emphasizing stable patterns of legal reasoning.
Overall, as shown in Figure~\ref{fig:graph_instead_case_grouped_bars_recall}, the proposed graph-based model consistently outperforms both the no-memory and case-retrieval baselines across all datasets and evaluation metrics, demonstrating its robustness and effectiveness as a structured experiential reasoning module.

The Legal Terminology Expansion Agent and the doctrinal interpretation layer also contribute positively to retrieval effectiveness. Their removal consistently decreases retrieval quality, indicating that both legal terminology alignment and doctrinal knowledge help bridge the conceptual gap between user narratives and formal legal language.
By contrast, the overall contribution of unification rulings appears limited. Removing the unification ruling layer produces almost no change in aggregate retrieval metrics. However, a more detailed analysis reveals that this observation is largely a consequence of averaging across queries with different levels of legal complexity.
To investigate this phenomenon further, Figure~\ref{fig:ablation_complexity} reports Recall@5 for each ablated configuration across single-article, two-article, and three-article query groups.

Several important observations emerge from this analysis.
First, the influence of the Graph-Based Experiential Memory becomes substantially stronger as legal complexity increases. While its removal already causes a noticeable decline for single-article questions, the effect becomes dramatic for three-article queries, where Recall@5 drops from 44.7\% to only 17.0\%. This behavior suggests that experiential legal knowledge is particularly valuable when multiple interacting legal provisions must be identified simultaneously.
Second, the importance of graph-based re-ranking also increases in complex legal scenarios. Removing this module reduces Recall@5 to 16.0\% in the three-article setting, confirming that structural reasoning over interconnected legal evidence becomes increasingly important as the number of relevant statutes grows.
Third, the role of unification rulings becomes more visible in complex retrieval scenarios. Although removing these rulings has almost no effect on aggregate performance, the performance gap becomes more apparent for multi-article queries, especially those involving three relevant legal provisions. This observation is consistent with the legal purpose of unification rulings in civil-law systems. Such rulings are typically issued to resolve ambiguous legal interpretations, exceptional circumstances, or conflicts in judicial practice rather than straightforward statutory applications. Consequently, their contribution is naturally concentrated in legally complex cases where multiple provisions interact and interpretation becomes more challenging.

Another factor limiting the overall impact of this component is the relatively small number of unification rulings available within the current knowledge base. The present system incorporates only 120 unification rulings, which is substantially fewer than the number of statutory articles and doctrinal interpretation resources. Despite this limited coverage, the observed improvements in complex retrieval scenarios suggest that expanding this collection could further enhance performance on legally intricate questions.

Overall, the ablation study demonstrates that the effectiveness of the proposed framework primarily stems from the interaction between the Dual Graph-based Re-ranking mechanism and the Graph-Based Experiential Memory. Meanwhile, query reformulation, terminology expansion, doctrinal interpretations, and unification rulings provide complementary gains that become increasingly valuable as legal complexity increases.


\begin{figure}
    \centering
    \includegraphics[width=0.95\textwidth]{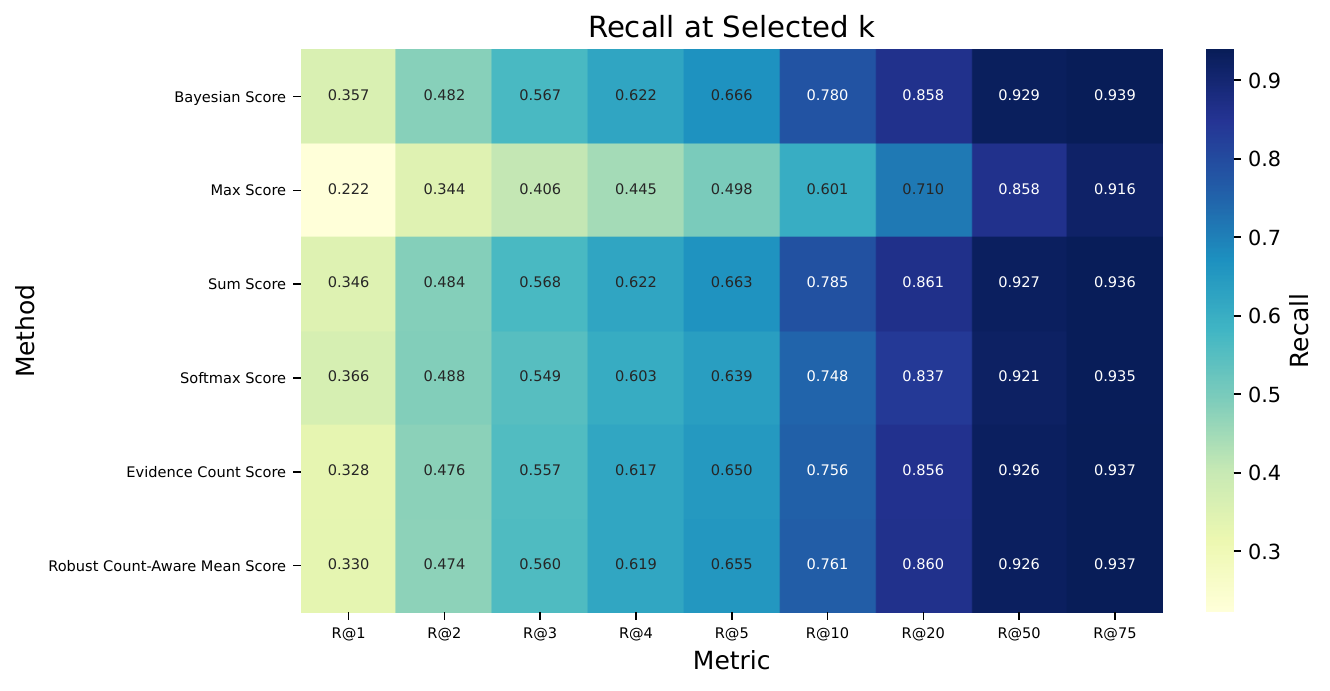}
    \caption{Comparison of different scoring aggregation functions for re-ranking.}
    \label{fig:scoring_heatmap}
\end{figure}

To further investigate the effectiveness of the proposed Dual Graph-based Re-ranking mechanism, we evaluate different scoring functions for aggregating evidence across the graph. As discussed in Section 4, the re-ranking stage relies on a scoring formula to transform node-level semantic similarities and structural relationships into a final article-level ranking. We compare our proposed approach against several common aggregation strategies: \textit{Max Score}, \textit{Sum Score}, \textit{Softmax Score}, \textit{Evidence Count Score}, and the \textit{Robust Count-Aware Mean Score}.

Figure~\ref{fig:scoring_heatmap} illustrates the performance of different aggregation strategies across various Recall@$k$ metrics. The results demonstrate that the Bayesian Score consistently achieves competitive performance across the evaluated retrieval depths, obtaining the highest recall at $k=5$, $50$, and $75$, with scores of 0.666, 0.929, and 0.939, respectively. Although the Softmax and Sum Score strategies achieve slightly higher recall at certain retrieval depths, the Bayesian approach effectively combines individual evidence strength with cumulative support from multiple evidence items.

In contrast, the Max Score strategy exhibits the lowest performance across all evaluated retrieval depths. This suggests that relying solely on a single ``best-matching'' chunk is insufficient for effective legal article retrieval, as it disregards the complementary evidence provided by multiple related legal fragments. The Sum and Softmax Score strategies substantially improve retrieval performance over the Max Score baseline, further highlighting the importance of aggregating multiple evidence items.

The Robust Count-Aware Mean Score and Evidence Count Score exhibit comparable performance, suggesting that the number of supporting evidence items provides a useful signal for legal article retrieval. Overall, the competitive performance of the Bayesian Score, particularly at $k=5$ and larger retrieval depths such as $k=50$ and $75$, supports the effectiveness of jointly considering evidence strength and cumulative support within the proposed dual graph-based re-ranking mechanism.

To evaluate the robustness of the proposed framework and its sensitivity to the choice of the underlying Large Language Model, we conduct a comparative analysis using five diverse models: {gemma4-31b} \cite{gemma4technicalreport2026}, {qwen3.6-35b-a3b} \cite{qwen36_35b_a3b}, {gemma3-27b} \cite{team2025kimi}, {gemma3-4b} \cite{team2025kimi}, and {gpt-5-nano} \cite{singh2025openai}. This experiment assesses whether the framework’s effectiveness is tied to a specific LLM’s internal knowledge or if it remains consistent across different architectures and scales.

\begin{figure}
\centering
\includegraphics[width=1\textwidth]{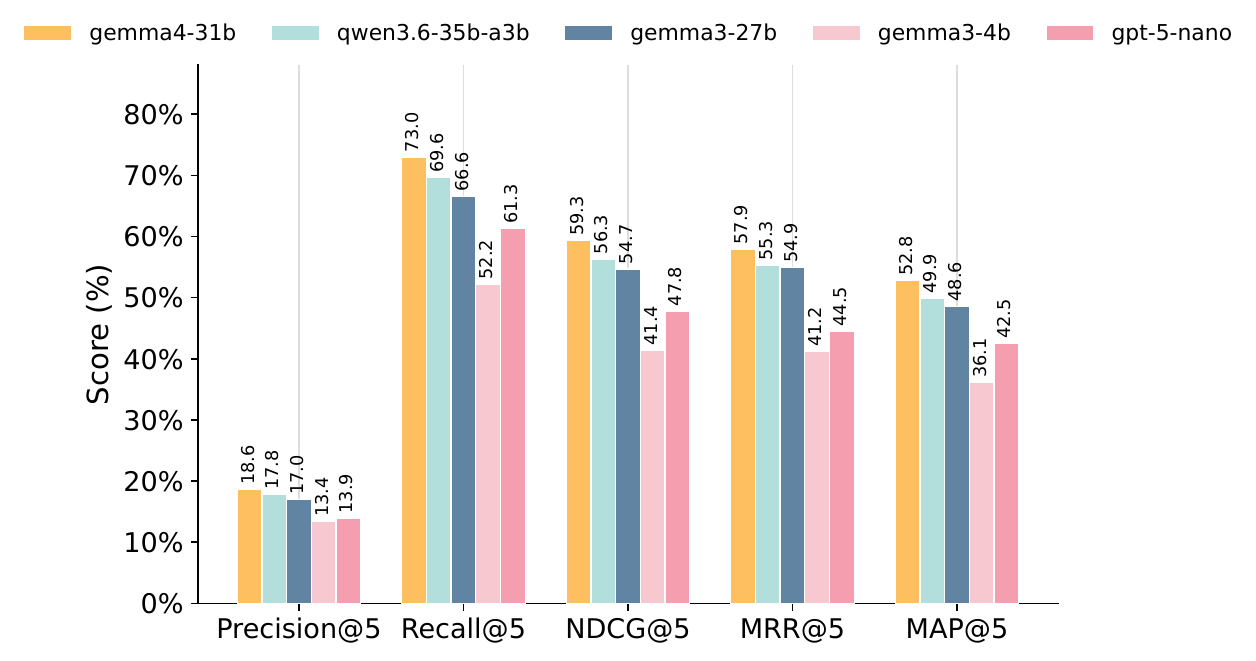}
\caption{Retrieval performance of the proposed framework across different LLM backends at $k=5$. The framework demonstrates consistent performance even when utilizing models with different architectural priors.}
\label{fig:retrieval_llm_comparison}
\end{figure}

Figure~\ref{fig:retrieval_llm_comparison} illustrates the performance across five key retrieval metrics.
Several critical observations can be drawn from these results:
First, a striking finding is the minimal performance variance among the high-capacity models. For instance, the difference in NDCG@5 between the top-performing {gemma4-31b} (59.3\%) and {gemma3-27b} (54.7\%) is only 4.6 percentage points, despite the generational and parameter differences. Similarly, in terms of Recall@5, {qwen3.6-35b-a3b} (69.6\%) and {gemma3-27b} (66.6\%) exhibit very similar behavior. This suggests that the framework successfully normalizes the output quality, meaning that as long as the base model possesses a threshold level of reasoning capability, the structural components of the framework (e.g., Dual Graph Re-ranking and Experiential Memory) dominate the final retrieval accuracy.

Second, the framework shows remarkable resilience with smaller models. While {gemma3-4b} represents the lower bound of performance (e.g., MAP@5 = 36.1\%), the {gpt-5-nano} model—despite its compact size—achieves a significantly higher MAP@5 of 42.5\% and a Recall@5 of 61.3\%. This performance is surprisingly close to that of much larger models. This indicates that the proposed architecture effectively compensates for the reduced internal parameters of smaller models by providing a structured retrieval-augmented context that guides the LLM through the complex legal reasoning process.

Third, the consistent ranking of models across all metrics (Precision, Recall, MRR, etc.) confirms that the framework’s benefits are universal and not biased toward a specific metric. The narrow gap between the 27b and 35b variants highlights that our approach has effectively utilized the available semantic information, and further scaling the LLM size yields diminishing returns. This is a crucial advantage for real-world legal applications where deploying slightly smaller but more efficient models (like 27b variants) can provide near-state-of-the-art performance within our framework.

In conclusion, this analysis demonstrates that the proposed framework is truly model-agnostic. The core strength of the system lies in its ability to transform raw, heterogeneous legal data into structured evidence paths. While a more powerful LLM naturally enhances performance, the framework’s architectural integrity ensures high-quality legal retrieval even under the constraints of different LLM backends.

\section{Conclusion}
\label{sec:conclusion}

This study introduced CLAREX, a graph-augmented multi-agent framework for Persian legal article retrieval that addresses the limitations of conventional retrieval approaches in bridging the gap between user expressions, statutory language, and practical legal knowledge. By integrating legal terminology expansion, query reformulation, graph-based experiential memory, and graph-aware re-ranking, CLAREX provides a unified retrieval framework that combines linguistic, structural, and experiential evidence.

Extensive experiments on a Persian legal benchmark demonstrated that the proposed framework consistently outperformed representative retrieval approaches, including semantic retrieval, reasoning-based retrieval, graph-based retrieval, and case-based methods. The improvements in retrieval effectiveness were further reflected in downstream legal reasoning tasks, where more accurate retrieval of legal evidence resulted in improved performance on bar examination questions. These findings highlight the importance of incorporating practical legal experience and relational knowledge structures beyond conventional text-based similarity.

The results suggest that effective legal retrieval requires not only improved query-document alignment but also mechanisms capable of capturing how legal provisions are interpreted and applied in real-world contexts. Although this study focuses on Persian legal resources, the proposed framework provides a generalizable direction for low-resource legal domains where annotated data and structured legal knowledge are limited.

Future research will explore enriching structured legal knowledge representations by incorporating larger and more diverse legal resources, expanding the experiential memory graph with additional legal cases and consultation patterns, and integrating further reasoning signals to improve the representation of complex legal relationships. Moreover, evaluating the framework across other legal systems and multilingual settings will provide insights into its generalizability beyond the Persian legal domain.

\printcredits

\bibliographystyle{unsrt}

\bibliography{cas-refs}

\appendix
\section{Appendix}

\renewcommand{\thefigure}{\Alph{section}.\arabic{figure}}
\setcounter{figure}{0}

\subsection{Additional Analysis by Query Complexity}
\label{appendix:complexity_analysis}

In addition to the MAP@5 results discussed in the main text, we further examine Recall@5 and NDCG@5 across different levels of query complexity. These additional results provide a more complete view of the retrieval behavior of the proposed framework when questions are associated with one, two, or three relevant legal articles.

As expected, both Recall@5 and NDCG@5 decrease as the number of relevant legal articles increases. This trend reflects the greater difficulty of multi-article legal retrieval, where the system must identify several interconnected statutory provisions rather than a single governing article.

For single-article queries, the proposed framework achieves a Recall@5 of 73.4\% and an NDCG@5 of 58.5\%, substantially outperforming all baselines. These results indicate that the model is highly effective not only at retrieving the correct legal article within the top-ranked candidates, but also at assigning it a favorable ranking position.

The superiority of the framework remains evident for two-article queries. In this setting, the proposed approach obtains a Recall@5 of 52.1\%, compared with 36.3\% for CBR-RAG and 28.9\% for the reasoning-focused legal baseline. The corresponding NDCG@5 results show the same general pattern, confirming that the proposed architecture is more successful at ranking multiple jointly relevant legal provisions near the top of the list.

The most challenging setting involves queries requiring three relevant legal articles. Even under this condition, the proposed framework maintains the best Recall@5 performance at 44.7\%, compared with 28.7\% for the strongest competing baseline. The NDCG@5 results likewise demonstrate a clear advantage for the proposed method, suggesting that it preserves ranking quality more effectively than competing approaches in complex multi-article legal scenarios.

Taken together, these appendix results reinforce the main findings reported in the paper. In particular, they show that the proposed framework offers not only stronger average ranking precision, as reflected by MAP@5, but also higher retrieval coverage and better ranking quality, as reflected by Recall@5 and NDCG@5. The gains become especially important as query complexity increases, highlighting the value of combining graph-based legal structure with case-based legal memory in challenging retrieval settings.

\begin{figure}
\centering

\begin{subfigure}{0.48\textwidth}
\centering
\includegraphics[width=\linewidth]{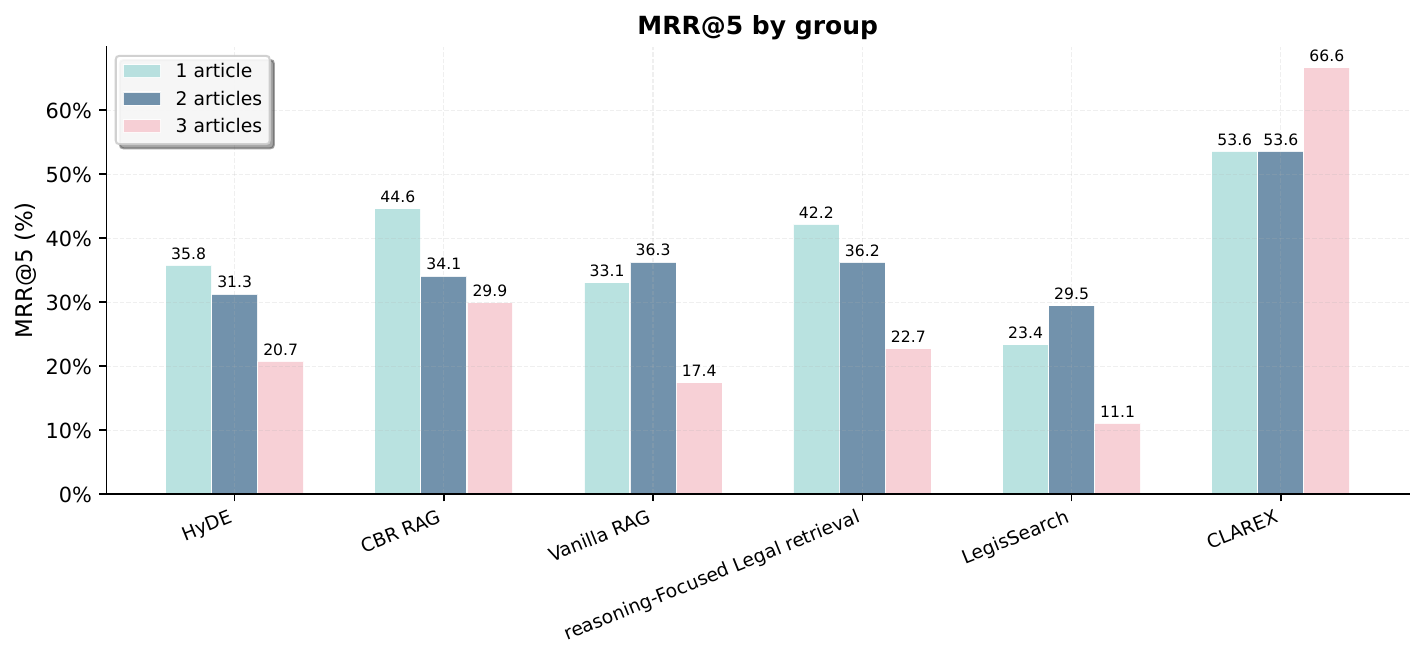}
\caption{MRR@5}
\end{subfigure}
\hfill
\begin{subfigure}{0.48\textwidth}
\centering
\includegraphics[width=\linewidth]{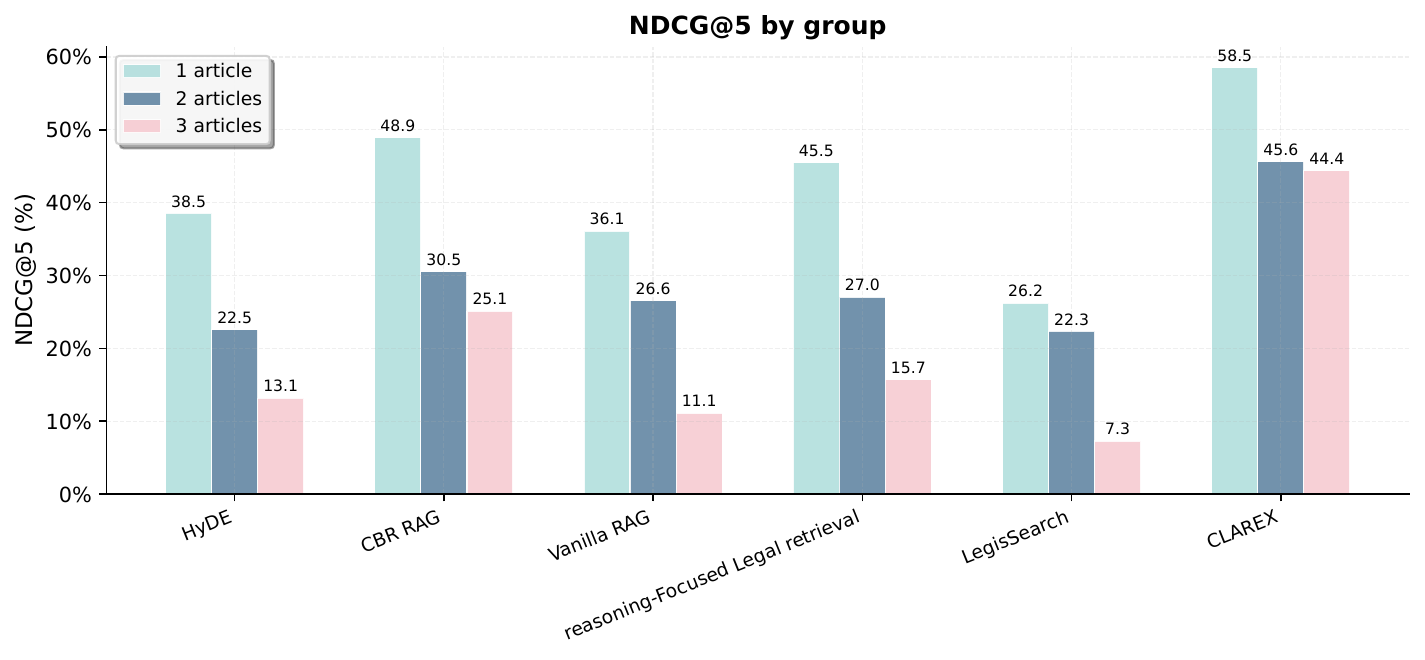}
\caption{NDCG@5}
\end{subfigure}

\vspace{0.3cm}

\begin{subfigure}{0.48\textwidth}
\centering
\includegraphics[width=\linewidth]{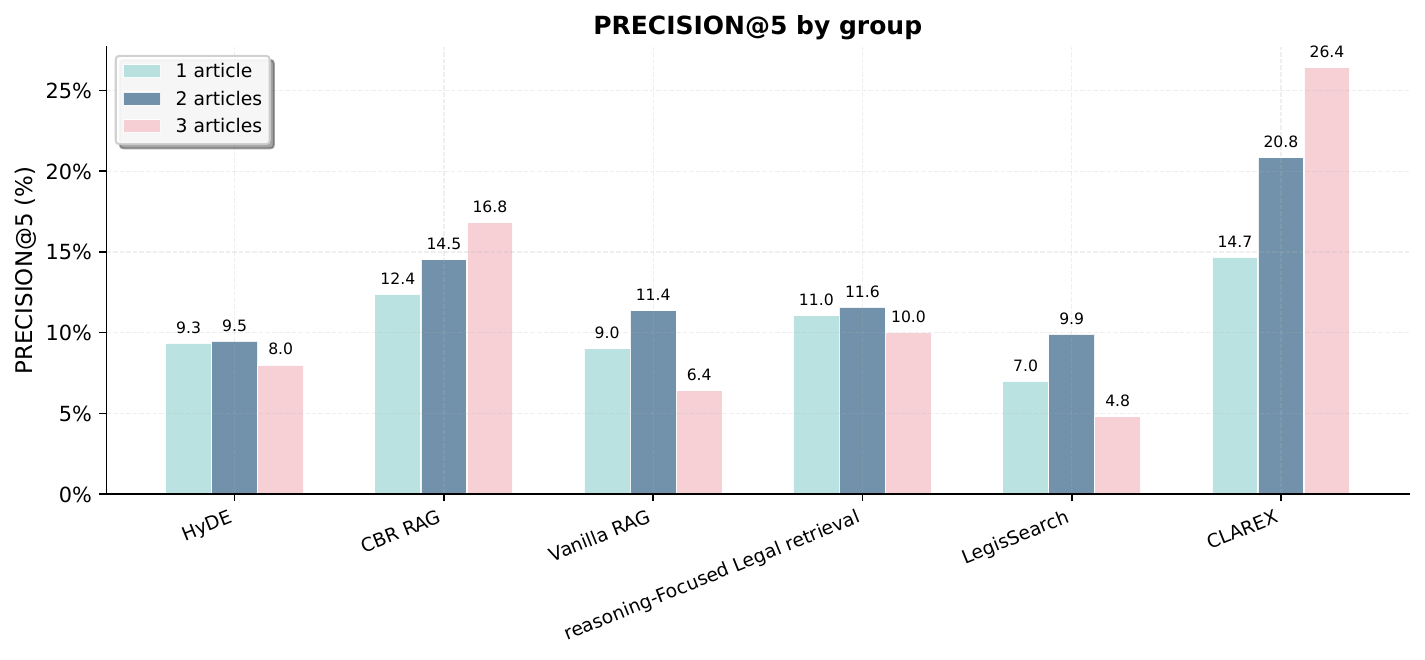}
\caption{Precision@5}
\end{subfigure}
\hfill
\begin{subfigure}{0.48\textwidth}
\centering
\includegraphics[width=\linewidth]{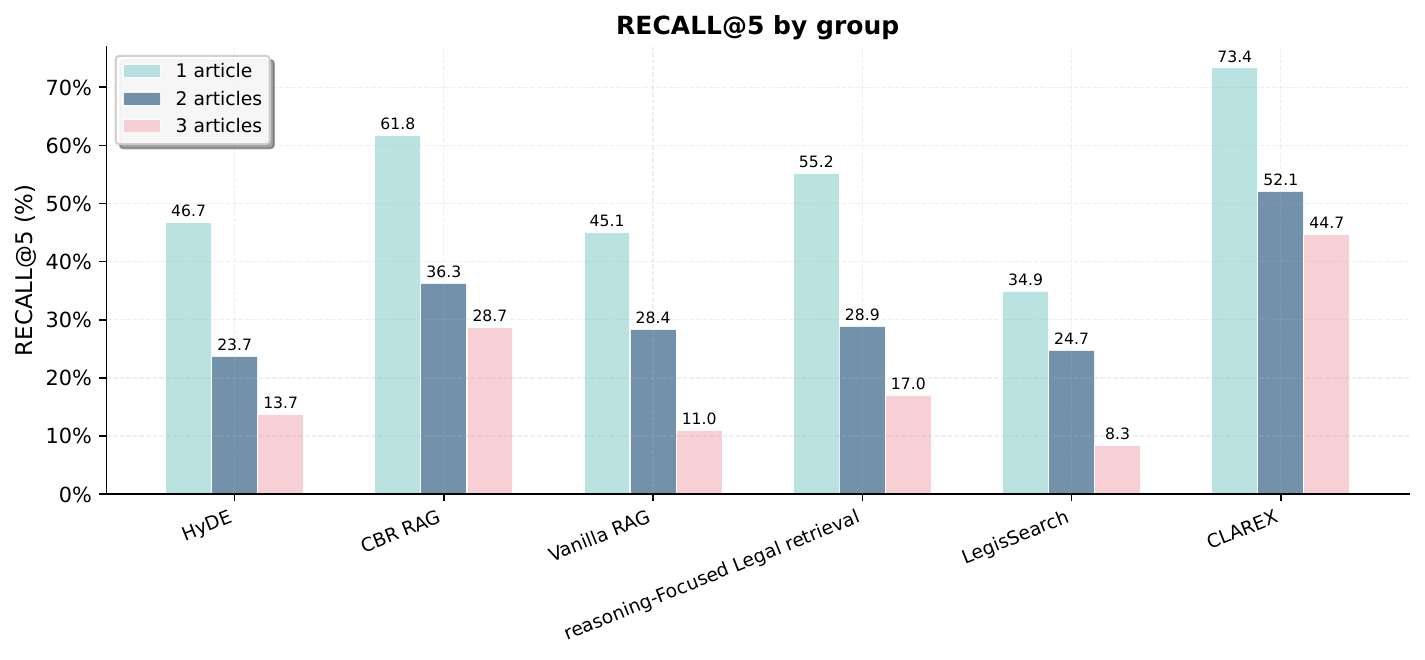}
\caption{Recall@5}
\end{subfigure}

\caption{Additional retrieval performance results across different query complexity levels.}
\label{fig:appendix_complexity_metrics}

\end{figure}

\end{document}